\documentclass[letterpaper]{article} %
\usepackage[ccby]{aaai2027}  %
\usepackage[hyphens]{url}  %
\usepackage{graphicx} %
\usepackage{natbib}  %
\usepackage{caption} %
\usepackage{cuted}

\usepackage{graphicx}
\usepackage{microtype}
\usepackage{xcolor}
\usepackage{multirow}

\usepackage{amsmath}
\usepackage{amssymb}
\usepackage{algorithm}
\usepackage{algpseudocode}
\usepackage[table]{xcolor}
\definecolor{mygreen}{RGB}{0,128,0}

\usepackage{natbib} 
\usepackage{newfloat}
\usepackage{listings}
\DeclareCaptionStyle{ruled}{labelfont=normalfont,labelsep=colon,strut=off} %
\floatstyle{ruled}
\newfloat{listing}{tb}{lst}{}
\floatname{listing}{Listing}

\usepackage{booktabs}

\newcommand{\venue}[1]{%
	\hspace{0.12em}\raisebox{-0.35ex}{%
		{\scriptsize\color{black}\itshape #1}%
	}%
}

\title{ReDAT: Reasoning-Enriched Description-Anchored Transfer for Open-Vocabulary Remote Sensing Scene Segmentation}
\author{
	Ziyi Wang\textsuperscript{\rm 1},
	Maonan Wang\textsuperscript{\rm 2},
	Ziyao Wang\textsuperscript{\rm 1},
	Hongyang Zhang\textsuperscript{\rm 1},
	Xianping Ma\textsuperscript{\rm 3}\corresponding,
	Man On Pun\textsuperscript{\rm 1}\corresponding
}
\affiliations{
	\textsuperscript{\rm 1}School of Science and Engineering,
	The Chinese University of Hong Kong, Shenzhen\\
	\textsuperscript{\rm 2}Department of Mechanical and Automation Engineering,
	The Chinese University of Hong Kong\\
	\textsuperscript{\rm 3}Faculty of Geosciences and Engineering,
	 Southwest Jiaotong University\\
	ziyiwang8@link.cuhk.edu.cn,
	maonanwang@cuhk.edu.hk,
	simonpun@cuhk.edu.cn
}

\begin{document}

\maketitle

\begin{abstract}
Recent advances in vision-language models have significantly promoted open-vocabulary remote sensing image semantic segmentation (OVRSIS). 
However, existing methods typically rely on isolated class names or fixed textual prompts, which provide limited visual guidance for remote sensing categories that vary substantially across regions and are often distinguished by their morphology and surrounding context. 
We observe that a category unseen during training is not necessarily entirely novel in the visual space, because its constituent visual attributes and spatial relations may already be encoded in representations learned from seen categories. 
Based on this observation, we propose ReDAT, a Reasoning-Enriched Description-Anchored Transfer paradigm for OVRSIS.
Specifically, our framework first synthesizes comprehensive textual profiles covering identity, texture, geometry, and context via a Multi-Expert Reasoning Description Synthesis (MRDS). 
To effectively harness these rich semantics, we integrate Semantically Anchored Visual Transfer (SAVT) into the hierarchical visual encoder, where textual semantics align with target-scene visuals to form aware anchors that transfer source-domain RS representations to the target RS scene.
Ultimately, Reliability Calibrated Class Refinement (RCCR) estimates the reliability of textual semantics in the current scene and selectively suppresses unreliable semantics during class refinement, thereby mitigating negative transfer.
Extensive experiments on 14 datasets spanning four RS scenarios, including entirely unseen scenes, demonstrate state-of-the-art performance. Code will be available at https://github.com/Wzysaber/ReDAT.
\end{abstract}

\section{Introduction}
Remote sensing (RS) image semantic segmentation is an important practical tool for real-world RS interpretation, aiming to assign a semantic category to every pixel in a geospatial scene.
Conventional methods \cite{chen2017deeplab,10764775,lyu2020uavid} are typically trained and evaluated under a closed-set assumption, requiring pixel-level annotations for all target categories.
Yet models trained on limited source datasets may encounter both unseen RS categories and previously unobserved geospatial scenes in real-world RS applications \cite{wang2021loveda,zhu2025skysense}.
Such open-world distribution shifts across geospatial scenes make repeated pixel-level annotation and model retraining impractical, thereby motivating the development of open-vocabulary RS image semantic segmentation (OVRSIS).

\begin{figure}
	\centering
	\includegraphics[width=0.47\textwidth]{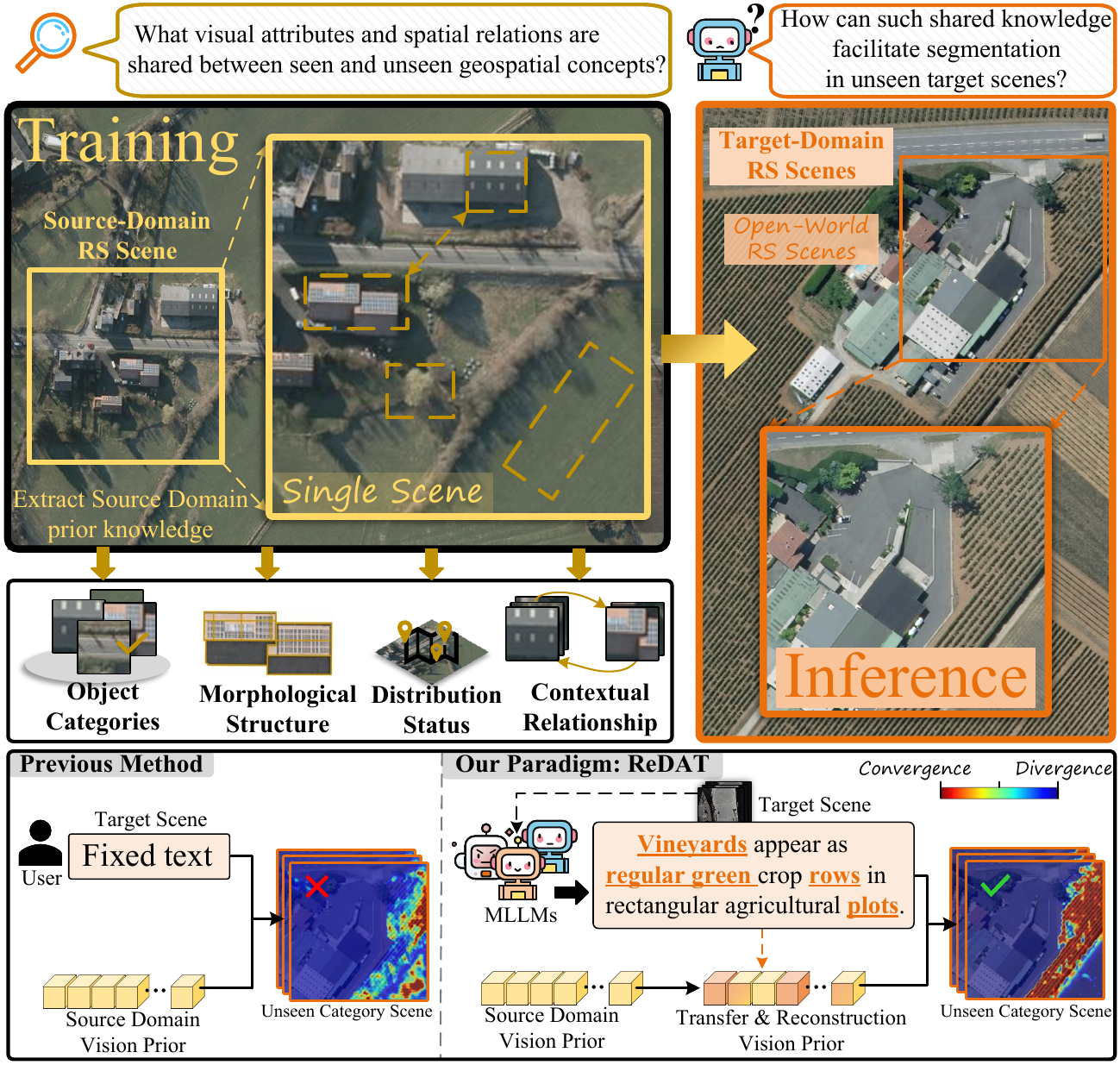}
	\captionof{figure}{Seen and unseen geospatial concepts may share visual attributes, morphological structures, spatial organization, and contextual relations (Top). Fixed text provides limited guidance for adapting source-domain visual priors, whereas ReDAT uses rich descriptions as semantic anchors to transfer and reorganize reusable visual knowledge for open-world Target RS sences (Bottom).}
	\label{fig:flow}
\end{figure}

\begin{figure*}
	\centering
	\includegraphics[width=1\textwidth]{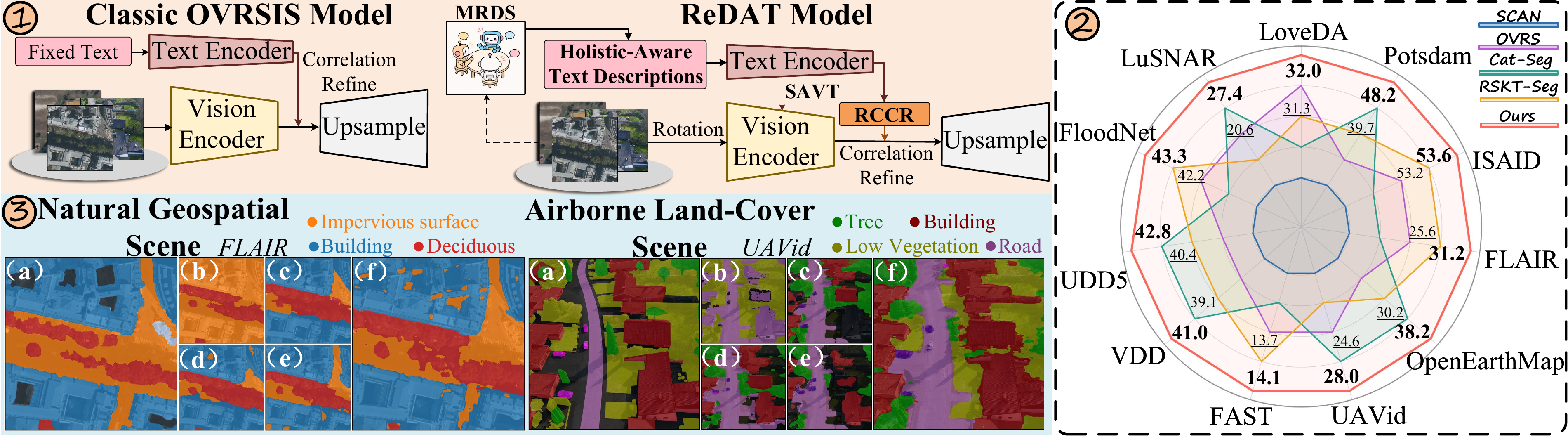}
	\captionof{figure}{Methods trained on DLRSD. (i) Comparison between OVRSIS methods and ReDAT framework.
		(ii) Comparison of segmentation performance across four distinct target remote sensing scenarios.
		(iii) Visualization of segmentation results on diverse RS scenes:
		a) Ground Truth, b) SCAN, c) OVRS, d) CAT-Seg, e) RSKT-Seg, and f) Ours: ReDAT.}
	\label{fig:Comperison}
\end{figure*}

Recent OVRSIS methods mainly focus on enhancing RS-aware visual representations, either by introducing domain-specific priors into visual encoders\cite{dutta2025aeroseg}, refining source-learned visual features, or improving decoding and upsampling strategies \cite{li2025segearth,li2026exploring,zhang2024rs5m}.
Although these designs improve cross-dataset generalization, their transfer capability remains largely dependent on the existing visual representations learned under source-domain supervision\cite{cho2024cat,xu2023side,yang2026test,tang2024lmseg,zhang2025tpov}.
Such representations are optimized around source categories and are not explicitly reorganized according to the visual evidence required by a particular unseen category or target scene.

Compounding this limitation, as shown in Fig.~\ref{fig:flow}(bottom) and in Fig.~\ref{fig:Comperison}, most OVRSIS methods still introduce unseen categories through class names or fixed text embeddings \cite{zermatten2025learning,zhu2023segprompt}.
These sparse semantic prototypes mainly specify category identity, but cannot adequately characterize category-related morphology, spatial organization, and contextual relationships\cite{li2025novel}.
Consequently, they provide insufficient semantic guidance for associating an unseen concept with reusable source-domain visual prior knowledge, limiting target-oriented visual prior transfer and reorganization in complex unseen RS scenes.

More importantly, we observe that unseen geospatial concepts are not necessarily entirely unknown in the visual space.
As illustrated in Fig.~\ref{fig:flow}(top), source-domain RS scenes contain prior knowledge beyond their explicit category labels, including object morphology, spatial organization, and contextual relationships.
Such visual properties are not exclusive to individual source categories and may be shared by unseen geospatial concepts.
For example, although \emph{vineyards} may be absent from the source annotations, their constituent cues, such as green vegetation textures, regular crop-row patterns, and rectangular agricultural plots, may already be partially represented by the source-trained visual encoder.
Therefore, the key challenge is not to learn an unseen concept entirely from scratch, but to discover and transfer reusable knowledge hidden in existing visual representations.
Rich textual descriptions can explicitly expose these shared visual attributes and spatial relations, thereby establishing semantic correspondence between source-domain visual priors and unseen geospatial concepts.

To address above challenges, we no longer treat text as a passive category prototype. Instead, we use it as an active semantic interface to identify and reorganize reusable source-domain visual evidence for transfer to unseen categories.
Accordingly, we propose \textbf{ReDAT}, a Reasoning-Enriched Description-Anchored Transfer paradigm for OVRSIS.
First, \textbf{Multi-Expert Reasoning Description Synthesis (MRDS)} converts abstract class names into expert descriptions of appearance, morphology, spatial organization, and scene context, providing semantic anchors for target-RS scene grounding.
Guided by these semantic anchors, \textbf{Semantically Anchored Visual Transfer (SAVT)} selects category-relevant evidence from source-learned multi-level representations and progressively transfers and reorganizes it during target-scene encoding, enabling pixel-level grounding of unseen RS categories.
Finally, \textbf{Reliability Calibrated Class Refinement (RCCR)} evaluates the scene-specific reliability of textual semantics through visual--language consistency and suppresses unreliable guidance, thereby mitigating negative transfer.
We conduct experiments on 14 RS datasets covering four distinct real-world scenarios, including entirely unseen Planetary scenes.
The main contributions are summarized as follows:
\begin{itemize}
	\item We investigate how description-derived semantics connect unseen RS geospatial concepts with reusable visual priors, enabling pixel-level grounding to transfer from seen to RS unseen categorieds scence.
	
	\item We propose the ReDAT paradigm for OVRSIS, which leverages rich category expert descriptions as semantic anchors to transfer and reorganize prior knowledge learned from known source-domain categories, thereby enabling the interpretation and segmentation of unseen RS scenes.
	
	\item Extensive experiments on 14 remote sensing datasets across four real-world RS scenarios demonstrate that ReDAT achieves superior segmentation performance.
\end{itemize}

\section{Related Works}

\subsection{Open-Vocabulary Semantic Segmentation.}
Open-vocabulary semantic segmentation (OVSS) uses vision-language models (VLMs) such as CLIP \cite{radford2021learning} to predict arbitrary text-defined categories.
Existing methods can be broadly categorized into training-free and source-trained. 
Training-free approaches primarily improve the transferability of visual representations through attention refinement, or spatial priors \cite{bousselham2024grounding,barsellotti2024training}. 
However, their performance largely depends on the inherent perception capability of pretrained visual encoders , limiting fine-grained localization in complex scenes. Source-trained approaches \cite{mukhoti2023open,li2025mask} instead adapt CLIP on generic source datasets to learn dense visual representations through direct visual-text alignment or lightweight trainable modules and semantic calibration \cite{xu2023side,xie2024sed,stojnic2025lposs}. Nevertheless, the learned visual representations remain dominated by source-category supervision \cite{stojnic2025lposs}. 
Consequently, these methods tend to reuse source-shaped visual features on target datasets rather than explicitly transferring pixel-level visual-semantic knowledge from seen to unseen categories.

\begin{figure*}
	\centering
	\includegraphics[width=1\textwidth]{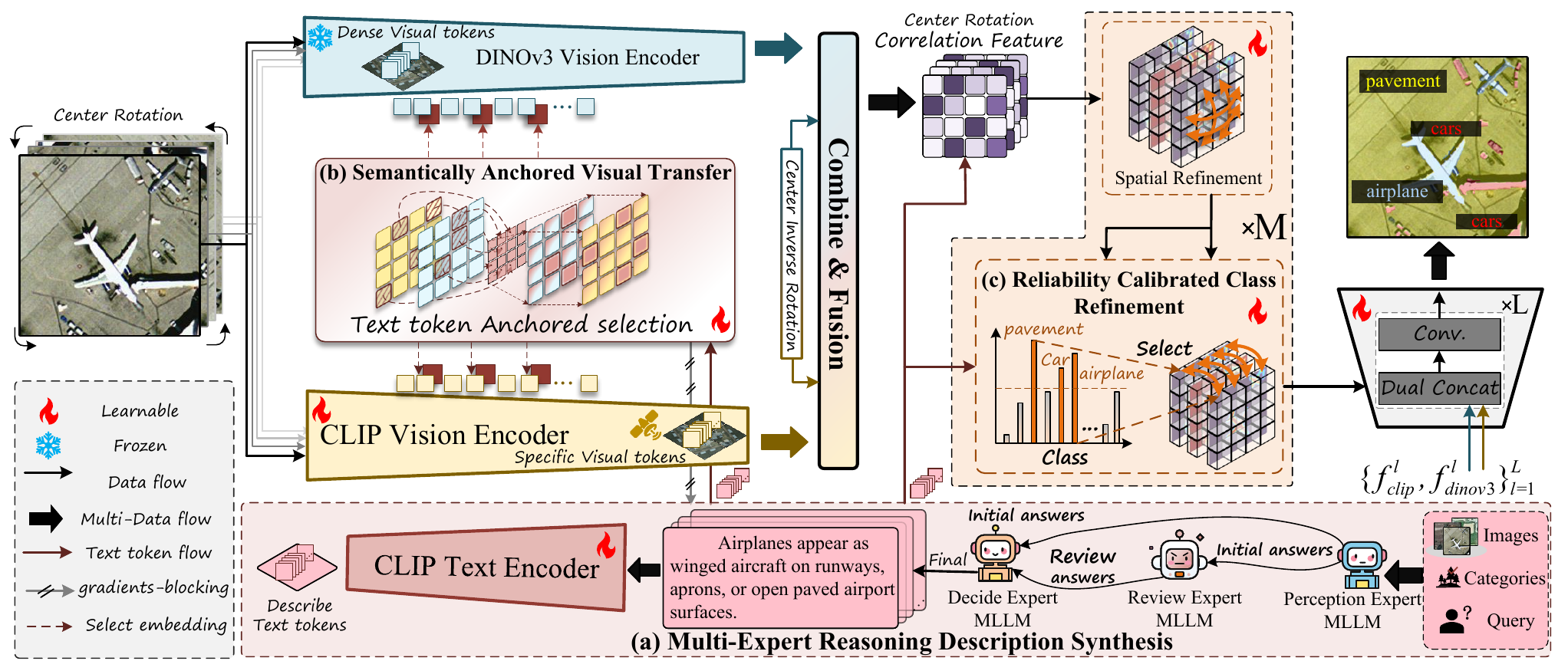}
	\captionof{figure}{	Framework of ReDAT includes: (a) MRDS generates rich category descriptions as semantic anchors. (b) SAVT transfers and reorganizes source-domain visual representations under semantic guidance. (c) RCCR suppresses unreliable textual cues and refines vision fusion. Finally, aware upsampling produces the final segmentation map.}
	
	\label{fig:network}
\end{figure*}
\begin{figure}
	\centering
	\includegraphics[width=0.47\textwidth]{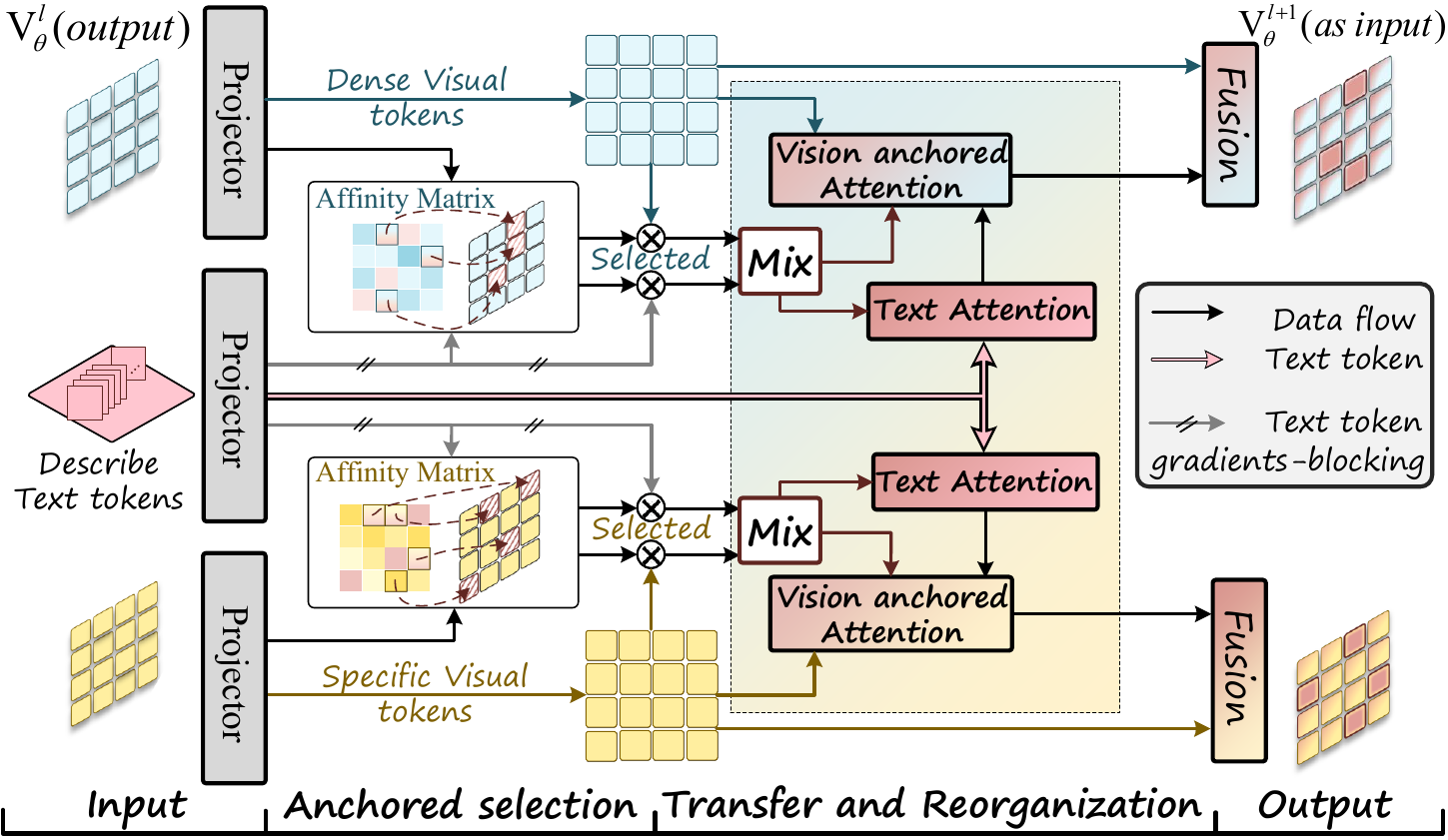}
	\captionof{figure}{Architecture of the Semantically Anchored Visual Transfer. The more detailed in appendix~A.}
	\label{fig:SAVT}
\end{figure}

\subsection{Open-Vocabulary Remote Sensing Image Segmentation.}
The emergence of OVRS has substantially stimulated research interest in OVRSIS. 
Building upon Cat-Seg \cite{cho2024cat}, OVRS \cite{cao2025open} introduces rotation aggregative and multi-scale refinement to accommodate arbitrary orientations and substantial scale variations in RS imagery . 
SegEarth-OV \cite{li2025segearth} proposes a general feature upsampler to restore spatial details in low resolution CLIP representations . 
UniGeoSeg \cite{ni2025unigeoseg} extends open-world geospatial segmentation to instruction driven settings .
GSNet \cite{ye2025towards} uses query-guided fusion of general and RS-specific features to improve seen-category segmentation.
RSKT-Seg \cite{li2026exploring} further models rotation invariance and incorporates an pretrained RS DINO \cite{caron2021emerging} encoder to improve cross-scene generalization . 
Despite these advances, existing methods mainly enhance RS specific visual priors, recover spatial details, or refine text-guided predictions, without explicitly adapting source-learned visual representations to target-domain categories.
In contrast, ReDAT uses rich class descriptions as semantic anchors to transfer and reorganize this grounding correspondence within multi-level visual representations.

\section{ReDAT Model}
\label{sec:method}

\paragraph{Problem Definition.}
Given a remote sensing (RS) image $\mathbf{X}\in\mathbb{R}^{H\times W\times 3}$ and a  category set $\mathcal{C}=\{c_k\}_{k=1}^{N_c}$, ReDAT generates expert-synthesized description $\mathcal{D}_k$ for each category $c_k$, forming $\mathcal{D}=\{\mathcal{D}_k\}_{k=1}^{N_c}$. Since the  RS scenes categories are dynamically specified during inference, the number of generated descriptions $N_c$ may vary across tasks. We further investigate how textual semantic anchors facilitate the transfer of source-learned prior knowledge to unseen RS scenes.

\subsection{Overview}
\label{sec:overview}

In this work, we introduce ReDAT as a new Reasoning enriched Description-Anchored Transfer paradigm for OVRSIS. Its architecture is shown in Fig.~\ref{fig:network}.
As illustrated in Fig.~2, OVRSIS largely inherits the basic OVS paradigm\cite{cho2024cat} and extends it to RS tasks. Therefore, we focus on ReDAT’s core components and omit shared architectural details for brevity\cite{cao2025open,li2026exploring}.

Existing OVRSIS methods commonly employ fixed textual prompts and directly apply generic visual representations learned under source category supervision to unseen geospatial scenes.
This results in two limitations: (i) Fixed textual embeddings provide abstract and ambiguous semantics that fail to capture each category’s distinctive appearance, spatial distribution, and scene context; and (ii) Visual priors learned from source-domain RS scenes are largely constrained by source-specific scene characteristics.

To address these limitations, ReDAT establishes a unified pathway of description anchoring, transfer-based reorganization, and semantic calibration fusion.
For a given RS image $\mathbf{X}\in\mathbb{R}^{H\times W\times 3}$ from the dataset,
\textbf{MRDS} generates a set of expert-level textual descriptions
$\mathcal{D}=\{D_1,\ldots,D_{K}\}$  and encodes them into text embeddings.
These description text token $\Phi_t$ serve assemantic anchors that specify the visual
evidence to be localized.
Tranfer by these semantic anchors, \textbf{SAVT} is inserted into multiple intermediate layers of the visual encoders $\mathrm{V}_{\mathrm{clip}}$ and $\mathrm{V}_{\mathrm{dinov3}}$ \cite{simeoni2025dinov3}. For each selected layer $l$ of branch $\theta$, SAVT takes the intermediate visual tokens ${Z}^{v_l}_{\theta}$ as input and produces
${\hat{Z}}^{v_l}_{\theta} 
=\text{SAVT}({Z}^{v_l}_{\theta}, \Phi_t )$,
where $\theta\in\{\mathrm{clip},\mathrm{dinov3}\}$. 
The transformed tokens are then fed back into the corresponding visual encoder and propagated through the subsequent layers. 
In this way, SAVT performs layer wise transfer and reorganization of visual evidence learned from seen scene, enabling robust generalization to unseen geospatial RS scenes.
Subsequently, \textbf{RCCR} filters unreliable description tokens through vision--language consistency and fuses the reliable ones with visual features for class refinement, thereby suppressing spurious responses and negative transfer.

\subsection{Multi-Expert Reasoning Description Synthesis}
\label{sec:mrds}

In OVRSIS, source-adapted VLMs commonly map target RS scenes and fixed class text into a shared embedding space. However, class names or fix text convey only abstract category identities and cannot adequately describe the appearance, spatial distribution, structural properties, and scene context of RS objects, often causing ambiguous visual grounding. 
Since seen and unseen geospatial categories share compositional scene attributes, these commonalities provide a prior basis for visual evidence transfer and reorganization. MRDS comprehensively characterizes the land-cover concepts that may appear in this target RS scenes.
As shown in Fig.~\ref{fig:network}(a), MRDS follows a perception, review, and decision workflow. The three stage reasoning process is formulated as:
\begin{equation}
	\begin{aligned}
		\widetilde{D}_k = E_{\mathrm{per}}(\mathcal{X}_k,R_k,Q),
		\  
		D_k = E_{\mathrm{dec}}(E_{\mathrm{rev}}(\widetilde{D}_k),\widetilde{D}_k),
	\end{aligned}
	\label{eq:mrds_reasoning}
\end{equation}
where $k$ indexes the queried category, $\mathcal{X}_k$ denotes image set, $R_k$ is the corresponding class names, and $Q$ description requirements. $E_{\mathrm{per}}$, $E_{\mathrm{rev}}$, and $E_{\mathrm{dec}}$ denote the perception, review, and decision experts, respectively. $\widetilde{D}_k$ is the initial category description, while $D_k$ is the final description synthesized from the candidate and its review feedback.
The CLIP text encoder then encodes $\mathcal{D}_k$ into a text embedding as:\begin{equation}
	\mathcal{D}=\{D_k\}_{k=1}^{K},
	\qquad
	\Phi_t=\operatorname{CLIP}_{\mathrm{text}}(\mathcal{D}).
	\label{eq:mrds_encoding}
\end{equation}

The three experts employ the same MLLM with distinct roles. Their offline-generated descriptions serve as semantic anchors, adding no MLLM overhead during segmentation. MLLM Expert roles are detailed in Appendix~C.

\subsection{Semantically Anchored Visual Transfer}

As shown in Fig.~\ref{fig:network}(b) and in Fig.~\ref{fig:SAVT}, SAVT is inserted into intermediate encoding layers of CLIP and DINOv3 to process specific and dense visual tokens, respectively. For branch $\theta \in\{\mathrm{clip},\mathrm{dinov3}\}$, the intermediate input and textual anchors are represented as
\begin{equation}
	\mathrm{Z}_{\theta}^{l}
	=\mathrm{V}_{\theta}^{l}(output)
	\quad
	{\Phi}_{t}'
	=P^{t}\!\left({\Phi _t}\right),
\end{equation}
where $\mathrm{V}_{\theta}^{l}(output)$ denotes the $\theta$ spatial visual tokens at layer $l$, \(P^{t}(\cdot)\) denotes the text projection, and ${\Phi}_{t}$ represents the input text tokens. The visual projector produces
$[{Q}_{\theta}^{l},{K}_{\theta}^{l},{V}_{\theta}^{l}]
=P_{\theta}^{v}({\mathrm{Z}}_{\theta}^{l})$.
The visual token keys and textual anchors construct the cross-modal affinity matrix as follow:
\begin{equation}
	S_{\theta}=\text{sim}(K_\theta^{l},	{\Phi}_{t}')
	\odot\text{Sinkhorn}(K_\theta^{l},{\Phi}_{t}'),
\end{equation}
where \(S_\theta\) denotes the visual--text affinity matrix calibrated by the Sinkhorn algorithm \cite{cuturi2013sinkhorn}. 
SAVT first selects the $m$ categories with the strongest scene-level responses and then locates $n$ under-aligned positions for each selected category:
\begin{equation}
	A_\theta=\text{SG}
	\left[
	\text{Gather}
	\left(V_\theta^l,\text{Select}_{m,n}(S_\theta )\right)
	\right],
\end{equation}
where $m$ is the number of selected categories and $n$ is the number of under-aligned positions selected for each category. $\text{Gather}$ extracts the corresponding visual anchors $A_\theta\in\mathbb{R}^{mn\times D_\theta}$ from $V_\theta^l$, while $\text{SG}$ stops gradients through the selection process.

The \emph{\text{MIX}} aggregates the two mask-selected responses as:
\begin{equation}
	A_\theta^{mix}
	=\text{Mix}
	\left(
	M_\theta^{v}\otimes F_\theta^{l},
	M_\theta^{t}\otimes\Phi_t'
	\right),
	\label{eq:savt_sum}
\end{equation}
where $M_\theta^{v}$ and $M_\theta^{t}$ denote the visual and textual selection masks derived from $A_\theta$, respectively, and $\otimes$ represents mask-guided multiplication. The resulting anchor $A_\theta^{mix}$ jointly incorporates selected visual evidence and textual semantics.

The aggregated anchors are further conditioned on the category descriptions and then propagated to the complete visual representation:
\begin{align}
	A_\theta^{t}
	=\text{Attn}_{t}
	(A_\theta^{mix},\Phi_t',\Phi_t')+A_\theta^{mix},\\
	\quad
	R_\theta^{l}
	=\text{Attn}_{v}
	(Z_\theta^{l},A_\theta^{mix},A_\theta^{t})+Z_\theta^{l},
\end{align}
where $\operatorname{Attn}_{t}$ injects textual semantics into the selected visual anchors, while $\operatorname{Attn}_{v}$ propagates the text-conditioned anchor information to the complete visual tokens.
Finally, the \emph{Fusion} integrates the transferred representation with the original visual features:
\begin{equation}
	\hat{Z}_\theta^{l}
	=Z_\theta^{l}+\eta_\theta R_\theta^{l},  
	\quad
	{\mathrm{V}}_{\theta}^{l+1}(\hat{Z}_\theta^{l}:as\ input) 
\end{equation}
where $\eta_\theta$ is a learnable coefficient controlling the transfer strength. The resulting visual tokens $\hat{Z}_\theta^{l}$ are returned to the original encoder hierarchy for subsequent representation learning. More details on the SAVT architecture and formulations are provided in Appendix~A.

\subsection{Reliability Calibrated Class Refinement}
Following SAVT-based transfer and reorganization, the CLIP and DINOv3 visual representations are independently correlated with the text tokens $\boldsymbol{\Phi}_t$ to construct class-wise correlation maps. The fused maps are processed by Spatial Refinement \cite{cho2024cat} to obtain ${F}_{\text{spa}}$. In parallel, the text tokens are averaged, normalized, and projected $P_{\text{class}}^t$ into the refinement space as $\mathbf{T}=P_{\text{class}}^t\!\left(\text{Norm}(\text{Mean}(\boldsymbol{\Phi}_t))\right)$. Before class refinement, RCCR evaluates the consistency between the class-specific representations as follow:
\begin{equation}
	\mathbf{P}_c
	=\text{Norm}
	\left(
	\text{GAP}({F}_c)
	\right),
	\quad
	s_c
	=\text{sim}(\mathbf{P}_c,\mathbf{T}_c),
	\label{eq:rccr_similarity}
\end{equation}
where \(\mathbf{F}_{c}\) denotes the category-\(c\) feature slice of \({F}_{\text{spa}}\), and \(\mathbf{T}_c\) denotes the corresponding textual feature in \(\mathbf{T}\).
$\operatorname{GAP}$ denotes global average pooling over the spatial dimensions. The reliability of each description is estimated according to its relative consistency with the current scene:
\begin{equation}
	r_c
	=r_{\min}
	+(1-r_{\min})
	\sigma
	\left[
	\beta
	\left(
	s_c-\frac{1}{N_c}\sum_{j=1}^{N_c}s_j
	\right)
	\right],
	\label{eq:rccr_reliability}
\end{equation}
where $\beta$ controls the sensitivity of reliability estimation and $r_{\min}$ specifies its lower bound. Before being fed into class refinement, each textual representation is calibrated as: 
\begin{equation}
	\widehat{\mathbf{T}}_c
	=
	\left[
	1+\lambda(r_c-1)
	\right]\mathbf{T}_c,
	\label{eq:rccr_calibration}
\end{equation}
where $\lambda$ controls the calibration strength. A lower $r_c$ suppresses textual semantics inconsistent with the current scene, while reliable descriptions are largely preserved.

Finally, the calibrated textual semantics guide class refinement and are residually fused with the spatially refined class-aware representation:
\begin{equation}
	\widehat{{F}}
	=
	{F}_{\text{spa}}
	+
	\text{Up}
	\left[
	\text{ClassRefine}
	\left(
	\text{Pool}({F}_{\text{spa}}),
	\widehat{\mathbf{T}}
	\right)
	\right].
	\label{eq:rccr_refinement}
\end{equation}

As shown in Fig.~\ref{fig:network}, after obtaining the spatially refined features ${F}_{\text{spa}}$, RCCR sequentially performs text reliability calibration, and class refinement, retaining reliable guidance while mitigating negative transfer.

\begin{algorithm}[t]
	\caption{ReDAT: Source RS Scene Training and Target RS Scenes Inference segmentation}
	\begin{algorithmic}[1]
		\Require Source pair $(X_s,Y_s)$ with descriptions $\mathcal{D}_s$
		\Require Target image $X_t$ with descriptions $\mathcal{D}_t$
		\Ensure Target prediction $Z_t$
		
		\Statex \textit{\textbf{Source-domain training}}
		\State $\Phi_s\gets E_{\mathrm{text}}(\mathcal{D}_s)$
		\For{$\theta\in\{\mathrm{clip},\mathrm{dinov3}\}$}
		\State $(V_s^\theta,G_s^\theta)\gets E_\theta^{\text{SAVT}}(X_s,\Phi_s)$
		\EndFor
		\State $C_s\gets\text{Fuse}
		[\text{Corr}(V_s^{\mathrm{clip}},\Phi_s),
		\text{Corr}(V_s^{\mathrm{dinov3}},\Phi_s)]$
		\State $F_s\gets
		[\text{RCCR}\circ\text{SpatialRefine}]^{M}
		(C_s,\Phi_s)$
		\State $Z_s\gets\text{Decoder}
		(F_s,G_s^{\mathrm{clip}},G_s^{\mathrm{dinov3}})$
		\State $\theta^{*}\gets
		\arg\min_{\theta}\text{BCE}(Z_s,Y_s)$
		
		\Statex \textit{\textbf{Target-domain zero-shot segmentation}}
		\State $\Phi_t\gets E_{\mathrm{text}}(\mathcal{D}_t)$
		\For{$\theta\in\{\mathrm{clip},\mathrm{dinov3}\}$}
		\State $(V_t^\theta,G_t^\theta)\gets E_{\theta,\theta^{*}}^{\mathrm{SAVT}}(X_t,\Phi_t)$
		\EndFor
		\State $C_t\gets\text{Fuse}
		[\text{Corr}(V_t^{\mathrm{clip}},\Phi_t),
		\text{Corr}(V_t^{\mathrm{dinov3}},\Phi_t)]$
		\State $F_t\gets
		[\text{RCCR}\circ\text{SpatialRefine}]_{\theta^{*}}^{M}
		(C_t,\Phi_t)$
		\State $Z_t\gets\text{Decoder}_{\theta^{*}}
		(F_t,G_t^{\mathrm{clip}},G_t^{\mathrm{dinov3}})$
		\State \Return $Z_t$
	\end{algorithmic}
\end{algorithm}

Taking the RCCR-refined representation as ${U}_0\!=\!\widehat{{F}}$, the decoder progressively restores its spatial resolution through $L=3$ stages, using CLIP and DINOv3 guidance ${{f}_{\mathrm{clip}}^{l},{f}_{\mathrm{dinov3}}^{l}}$ from encoder layers $\{5,11,17\}$. At each stage, the upsampled feature is concatenated with the corresponding visual guidance, followed by convolutional refinement:
\begin{equation}
	{U}_{l}
	=
	\text{Conv}_{l}(\text{concat}
	\left[
	\text{Up}({U}_{l-1}),
	{f}_{\mathrm{clip}}^{l},
	{f}_{\mathrm{dinov3}}^{l}
	\right]),
 l=1,2,3,
	\label{eq:decoder_upsampling}
\end{equation}

A final 3$\times$3 convolution is used to produce segmentation logits. ReDAT is trained on source-domain RS scenes using only cross-entropy loss \cite{mao2023cross}.

\begin{table*}[t!]
	\centering
	 \small
	 \setlength{\tabcolsep}{2.1pt}
	 
		\begin{tabular}{l|ccccccc|cc}
			\toprule
			\multicolumn{1}{c|}{\multirow{2}[4]{*}{\textbf{Method}}} &
			\multicolumn{7}{c|}{\textbf{Natural Geospatial Scenes}} &
			\multicolumn{2}{c}{\textbf{Mean of All Datasets}} \\
			\cmidrule(lr){2-8}\cmidrule(l){9-10}
			& LoveDA & Potsdam & ISAID & FLAIR & Vaihingen & DLRSD &
			OEM & Mean-mIoU & Mean-mACC \\
			\midrule
			
			\multicolumn{10}{c}{\textbf{\textit{Trained on OpenEarthMap}}} \\
			
			SCAN\venue{CVPR2024} &
			25.18/37.69 & 20.43/40.31 & 34.11/50.13 & 19.52/37.16 &
			7.90/25.31 & 18.77/47.47 & - & 20.99 & 39.68 \\
			
			SAN\venue{CVPR2023} &
			36.66/55.93 & 33.70/44.64 & 16.29/31.41 & 24.14/43.31 &
			33.34/45.04 & 17.18/33.05 & - & 26.89 & 42.23 \\
			
			SED\venue{CVPR2024} &
			\underline{37.30}/\underline{59.95} &
			30.53/47.34 & 37.71/54.71 & 25.21/41.60 &
			30.93/46.10 & 24.76/47.60 & - & 31.07 & 49.55 \\
			
			Cat-Seg\venue{CVPR2024} &
			36.15/59.16 & 40.74/56.63 & 37.18/61.13 & 29.48/45.59 &
			40.40/54.24 & 31.09/49.99 & - & 35.84 & 54.46 \\
			
			OVRS\venue{TGRS} &
			35.26/58.29 & 39.82/52.82 &
			46.53/\underline{69.57} & 26.38/43.67 &
			39.75/53.69 & 29.33/51.83 & - & 36.18 & 54.98 \\
			
			GSNet\venue{AAAI2025} &
			35.55/57.77 & 39.68/56.72 &
			\underline{47.68}/63.31 & 29.38/45.94 &
			41.07/58.16 & 29.01/54.41 & - & 37.06 & 56.05 \\
			
			X-agent\venue{ACMMM2025} &
			29.53/50.89 & 40.41/54.49 & 38.92/60.17 & 24.30/41.76 &
			\underline{42.90}/56.38 & 24.50/48.02 &
			- & 33.43 & 51.95 \\
			
			RSKT-Seg\venue{AAAI2026} &
			31.91/58.66 &
			\underline{46.59}/\underline{64.96} &
			\textbf{49.39}/\textbf{72.01} &
			\underline{29.87}/\underline{46.56} &
			\textbf{46.92}/\underline{63.79} &
			\underline{32.35}/\underline{56.93} &
			- & \underline{39.51} & \underline{60.49} \\
			
			\rowcolor{gray!20}
			\addlinespace[1pt]
			ReDAT\venue{Ours} &
			\textbf{43.81}/\textbf{71.64} &
			\textbf{47.98}/\textbf{65.76} &
			46.02/65.60 &
			\textbf{37.06}/\textbf{54.24} &
			38.13/\textbf{64.59} &
			\textbf{33.95}/\textbf{59.86} &
			- &
			\textbf{41.16\venue{(1.65$\uparrow$)}}  &
			\textbf{63.62\venue{(3.13$\uparrow$)}}\\
			
			\midrule

			\multicolumn{10}{c}{\textbf{\textit{Trained on DLRSD}}} \\
			
			SCAN\venue{CVPR2024} &
			21.51/37.87 & 24.11/36.34 & 41.07/60.11 & 18.14/32.72 &
			7.73/20.69 & - & 18.51/35.59 & 21.85 & 37.22 \\
			
			SAN\venue{CVPR2023} &
			25.69/48.75 & 36.92/49.10 & 34.25/53.66 & 18.82/34.84 &
			38.55/55.74 & - & 27.27/44.80 & 30.25 & 47.82 \\
			
			SED\venue{CVPR2024} &
			25.57/47.16 & 23.60/36.42 & 41.04/57.13 & 20.43/33.71 &
			32.91/48.72 & - &
			\underline{33.90}/\underline{53.37} &
			29.58 & 46.09 \\
			
			Cat-Seg\venue{CVPR2024} &
			28.63/38.73 & \underline{39.74}/53.38 &
			51.51/65.70 & 20.59/37.22 &
			42.79/62.10 & - & 30.16/48.65 &
			35.57 & 50.96 \\
			
			OVRS\venue{TGRS} &
			31.26/54.89 & 36.07/50.11 & 52.75/68.63 & 20.84/37.55 &
			42.86/\underline{62.72} & - & 29.47/50.44 &
			35.54 & 54.06 \\
			
			GSNet\venue{AAAI2025} &
			\underline{31.78}/\underline{56.56} &
			38.79/\underline{58.85} &
			52.65/69.11 & 21.94/40.64 &
			\underline{42.96}/60.85 & - & 28.08/45.28 &
			36.03 & 55.22 \\
			
			X-agent\venue{ACMMM2025} &
			28.11/51.88 & 32.21/46.94 & 39.76/60.02 & 21.76/36.12 &
			39.50/55.16 & - & 26.96/43.39 & 31.38 & 48.92 \\
			
			RSKT-Seg\venue{AAAI2026} &
			30.92/54.40 & 36.56/58.11 &
			\underline{53.23}/\textbf{71.21} &
			\underline{25.63}/\underline{41.39} &
			\textbf{43.18}/\textbf{64.74} &
			- & 29.51/48.16 &
			\underline{36.51} & \underline{56.34} \\
			
			\rowcolor{gray!20}
			\addlinespace[1pt]
			ReDAT\venue{Ours} &
			\textbf{32.02}/\textbf{57.38} &
			\textbf{48.25}/\textbf{65.45} &
			\textbf{53.61}/\underline{70.01} &
			\textbf{31.14}/\textbf{46.60} &
			40.04/61.20 & - &
			\textbf{38.23}/\textbf{58.99} &
			\textbf{40.55\venue{(4.04$\uparrow$)} } &
			\textbf{59.94\venue{(3.60$\uparrow$)} } \\
			
			\bottomrule
		\end{tabular}%
	
	\caption{Main Results on Natural Geospatial Scene Datasets. Results are reported as mIoU/mACC (\%); Mean denotes the average across datasets. OEM denotes OpenEarthMap. SED uses ConvNeXt-L, while all other methods use ViT-L.}
	\label{tab:Comparison_single}
\end{table*}

\begin{table*}[t!]
	\centering
	\small
	\setlength{\tabcolsep}{3.3pt} %
		\begin{tabular}{l|cccc|c|cc}
			\toprule
			\multicolumn{1}{c|}{\multirow{2}[4]{*}{\textbf{Method}}} &
			\multicolumn{4}{c|}{\textbf{Airborne Land-Cover Scenes}} &
			\multicolumn{1}{c|}{\textbf{Disaster Area Scenes}} &
			\multicolumn{2}{c}{\textbf{Unseen Planetary Scenes}} \\
			\cmidrule(lr){2-5}
			\cmidrule(lr){6-6}
			\cmidrule(l){7-8}
			& UAVid & FAST & VDD & UDD5 &
			FloodNet & AI4Mars & LuSNAR \\
			\midrule
			\multicolumn{8}{c}{\textbf{\textit{ Trained on DLRSD}}} \\
			
			SCAN\venue{CVPR2024} &
			14.55/29.31 &
			6.91/14.86 &
			29.30/48.45 &
			35.27/46.01 &
			23.58/34.66 &
			29.85/50.23 &
			16.51/20.72 \\
			
			SAN\venue{CVPR2023} &
			15.23/26.51 &
			7.89/17.78 &
			36.61/51.91 &
			37.61/\underline{61.47} &
			35.24/49.81 &
			23.39/39.57 &
			10.60/23.35 \\
			
			SED\venue{CVPR2024} &
			15.54/28.55 &
			11.89/\underline{24.65} &
			32.64/51.59 &
			39.99/53.21 &
			36.57/\textbf{58.96} &
			31.97/53.15 &
			9.49/27.64 \\
			
			Cat-Seg\venue{CVPR2024} &
			\underline{24.60}/38.98 &
			10.05/23.33 &
			\underline{39.11}/55.43 &
			\underline{40.43}/55.49 &
			39.25/\underline{56.07} &
			33.53/44.06 &
			20.58/33.59 \\
			
			OVRS\venue{TGRS} &
			23.51/37.47 &
			12.47/24.03 &
			37.01/\underline{56.73} &
			37.47/56.77 &
			40.57/53.15 &
			34.45/48.35 &
			18.52/25.99 \\
			
			GSNet\venue{AAAI2025} &
			24.58/\underline{39.11} &
			12.65/23.24 &
			37.35/55.13 &
			37.19/57.46 &
			39.74/54.70 &
			\underline{37.22}/52.26 &
			16.85/25.45 \\
			
			X-agent\venue{ACM MM2025} &
			23.41/35.34 &
			11.17/21.61 &
			37.47/53.93 &
			34.48/49.29 &
			34.43/46.05 &
			31.42/49.82 &
			\underline{26.21}/\underline{36.69} \\
			
			RSKT-Seg\venue{AAAI2026} &
			22.66/36.54 &
			\underline{13.68}/24.60 &
			38.89/56.60 &
			40.23/59.08 &
			\underline{42.21}/53.63 &
			\textbf{38.32}/\textbf{62.83} &
			18.23/24.59 \\
			
			\rowcolor{gray!20}
			ReDAT\venue{Ours} &
			\textbf{27.97}/\textbf{45.92} &
			\textbf{14.13}/\textbf{25.20} &
			\textbf{41.04}/\textbf{60.43} &
			\textbf{42.77}/\textbf{62.44} &
			\textbf{43.32}/55.73 &
			34.76/\underline{59.43} &
			\textbf{27.44}/\textbf{44.35} \\
			
			\bottomrule
		\end{tabular}%

	\caption{Main results across diverse remote sensing scenes. Additional experiments are presented in Appendix~E.}
	\label{tab:Comparison_multi}
\end{table*}
\section{Experiments}

\subsection{Experimental setting}

\paragraph{Datasets.}
Experiments cover 14 datasets across four geospatial scenarios: natural geospatial scenes (LoveDA, Potsdam, iSAID, FLAIR, Vaihingen, DLRSD, and OpenEarthMap), airborne land-cover scenes (UAVid, FAST, VDD, and UDD5), disaster-area scenes (FloodNet), and unseen planetary scenes (LuSNAR and AI4Mars). We train separately on DLRSD and OpenEarthMap to evaluate cross-dataset generalization.  more detial about datasets in appendix~B.

\paragraph{Implementation Details of ReDAT.}
ReDAT is implemented with PyTorch and Detectron2. CLIP ViT-L/14@336 and DINOv3 ViT-L/16 are adopted to extract RS-specific semantic representations and generic dense structural representations, respectively. DINOv3 uses weights pretrained on LVD-0.3B. DINOv3 remains frozen, while the CLIP attention parameters are fine-tuned with a learning rate of $2\times10^{-6}$. The remaining trainable parameters are optimized using AdamW with an initial learning rate of $2\times10^{-4}$ and a weight decay of $1\times10^{-4}$. Training runs for 40,000 iterations with a batch size of 4. The RCCR reliability calibration strength $\lambda$  is set to 0.25, while SAVT and RCCR are enabled after a 5000-iteration ReDAT warm-up. The center rotation angles are set to $\{0^\circ, 90^\circ, 180^\circ, 270^\circ\}$. The number of refinement blocks $M$ is set to 3 and 2 for DLRSD and OpenEarthMap, respectively. All experiments are conducted on a single NVIDIA A800 GPU with 80 GB memory.

\subsection{Analysis Study On ReDAT}
For subsequent ablation studies, we use the average performance across the Natural Geospatial Scene datasets, \textbf{with all models trained on DLRSD}, as the evaluation metric. Additional ablation studies are presented in Appendix~D.

\paragraph{Results of ReDAT Across Different Scenes}
Across datasets spanning four types of RS scenes, our method consistently outperforms SOTA OVRS and OVRSIS approaches. As shown in Table~\ref{tab:Comparison_single}, ReDAT outperforms the latest related method on natural geospatial scenes, improving the mean-mIoU and mean-mACC by 4.04\% and 3.60\%, respectively. This further validates our insight that shared intrinsic cues enable source-domain knowledge to be transferred and reorganized for target RS scenes. We further evaluate ReDAT on datasets with substantial scene shifts, including entirely unseen planetary terrains, demonstrating its strong generalization capability. ReDAT achieves the best performance across multiple scene datasets, with mIoU scores of 27.44\%, 41.04\%, and 43.32\% on LuSNAR, VDD, and FloodNet, respectively. Notably, transfer-aware perception depends on source-domain priors. As shown in Table~\ref{tab:Comparison_single}, different source RS scene may lead to improved performance on the same target scence.

\begin{table}[t!]
	\centering
	\small
	\setlength{\tabcolsep}{3pt} %
	\begin{tabular}{cccc|cc}
		\toprule
		Baseline & +MRDS  & +SAVT  & +RCCR  & mIoU(\%)$\uparrow$  & mACC(\%)$\uparrow$ \\
		\midrule
		\checkmark     &       &       &       & 35.72 & 55.87 \\
		\checkmark     & \checkmark     &       &       & 36.59 & 56.62 \\
		\checkmark     & \checkmark     & \checkmark     &       & \underline{39.77} & \underline{58.81} \\
		\checkmark     &       & \checkmark     & \checkmark     & 37.92 & 57.37 \\
		\rowcolor{gray!20}
		\checkmark     & \checkmark     & \checkmark     & \checkmark     &\textbf{40.55} &\textbf{59.94} \\
		\bottomrule
	\end{tabular}%
	\caption{The Effectiveness of ReDAT Components}
	\label{tab:Effectiveness}%
\end{table}%

\paragraph{The Effectiveness of Different Components.}
As shown in Table~\ref{tab:Effectiveness}, we conduct detailed ablation studies on the core components and evaluate their contributions using the mean segmentation performance across the Natural Geospatial Scene datasets.
The baseline adopts part of the basic OVRSIS framework, as shown in Fig.~\ref{fig:Comperison}(i). It can be observed that using MRDS alone to supplement scene-level spatial and texture information yields only limited gains in target-scene segmentation, highlighting the need to transfer source-domain RS priors. The introduction of SAVT realizes this transfer mechanism, improving the mean mIoU from 36.59\% to 39.77\%. Moreover, Fig.~2 provides visual analysis.
Notably, we further investigate the impact of textual richness on model understanding. As shown in Table~\ref{tab:Effectiveness}, textual understanding provides limited gains at low transfer levels. However, as the degree of transfer increases, it becomes crucial for reorganizing source-domain knowledge in target RS scenes.

\begin{table}[htbp]
	\centering
	\small
	\setlength{\tabcolsep}{1pt}
		\begin{tabular}{c|cccc}
			\toprule
			Method & Potsdam & VDD & FloodNet & LuSNAR \\
			\midrule
			SCAN & 24.11 & 29.30 & 23.58 & 16.51 \\
			\rowcolor{gray!20}
			+ReDAT &
			\textbf{24.82 \venue{(+0.71$\uparrow$)}} &
			\textbf{31.10 \venue{(+1.80$\uparrow$)}} &
			\textbf{26.20 \venue{(+2.62$\uparrow$)}} &
			\textbf{20.38 \venue{(+3.87$\uparrow$)}} \\
			\midrule
			CAT-Seg & 39.74 & 39.11 & 39.25 & 20.58 \\
			\rowcolor{gray!20}
			+ReDAT &
			\textbf{42.20 \venue{(+2.46$\uparrow$)}} &
			\textbf{41.30 \venue{(+2.19$\uparrow$)}} &
			\textbf{42.16 \venue{(+2.91$\uparrow$)}} &
			\textbf{23.64 \venue{(+3.06$\uparrow$)}} \\
			\midrule
			OVRS & 36.07 & 37.01 & 40.57 & 18.52 \\
			\rowcolor{gray!20}
			+ReDAT &
			\textbf{44.81 \venue{(+8.74$\uparrow$)}} &
			\textbf{42.01 \venue{(+5.00$\uparrow$)}} &
			\textbf{41.84 \venue{(+1.27$\uparrow$)}} &
			\textbf{25.23 \venue{(+6.71$\uparrow$)}} \\
			\bottomrule
		\end{tabular}

	\caption{Results (mIoU\%) of different methods with ReDAT.}
	\label{tab:different_method}
\end{table}

\paragraph{Generalization to Various Methods.}
To validate the generality of our approach, we integrate ReDAT’s core components, MRDS and SAVT, into SCAN, CAT-Seg, and OVRS, with method-specific adaptations to their architectures and hyperparameters.
As shown in Table~\ref{tab:different_method}, segmentation performance improves across datasets from diverse scenarios. On Potsdam, the mIoU of SCAN, CAT-Seg, and OVRS increases by 4.39\%, 2.46\%, and 8.74\%, respectively.
Notably, OVRS achieves the largest gain, indicating that rotation enables SAVT to capture complementary source priors across orientations. ReDAT similarly employs rotation invariance to enhance knowledge transfer to target RS scenes.

\subsection{Analysis of Visualization}
As shown in Fig.~\ref{fig:Comperison}(iii), We visualize and compare segmentation results across diverse target RS scenes. ReDAT segments unseen categories more accurately than existing OVRSIS methods, such as ``tree'' and ``road''. Additional visualizations and analyses are provided in Appendix~E.

\begin{figure} [H]
	\centering
	\includegraphics[width=0.47\textwidth]{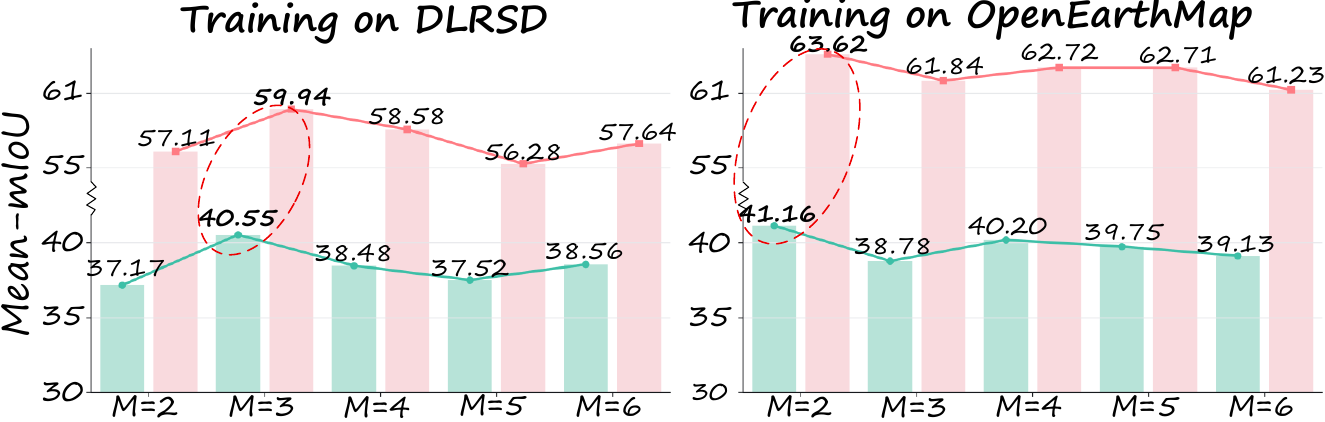}
	\captionof{figure}{Effect of the Number of refine layer $M$.  }
	\label{fig:layer}
\end{figure}

\paragraph{Hyperparameter Analysis.}

\begin{figure} 
	\centering
	\includegraphics[width=0.47\textwidth]{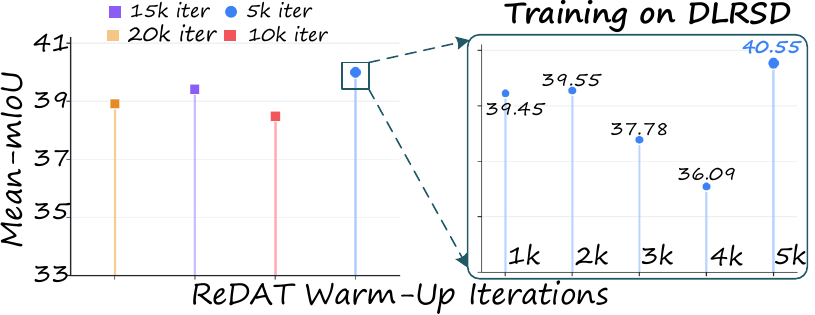}
	\captionof{figure}{Effect of the ReDAT warm-up iterations.}
	\label{fig:iter}
\end{figure}

We analyze how refinement layer comprising Spatial Refinement and RCCR affect visual prior transfer and reorganization. Fig.~\ref{fig:layer} reports the optimal setting for each dataset. As shown in Fig.~\ref{fig:iter}, early representations are underdeveloped, so SAVT and RCCR are activated after an optimal 5K-iteration warm-up.

\begin{figure}[H]
	\centering
	\includegraphics[width=0.47\textwidth]{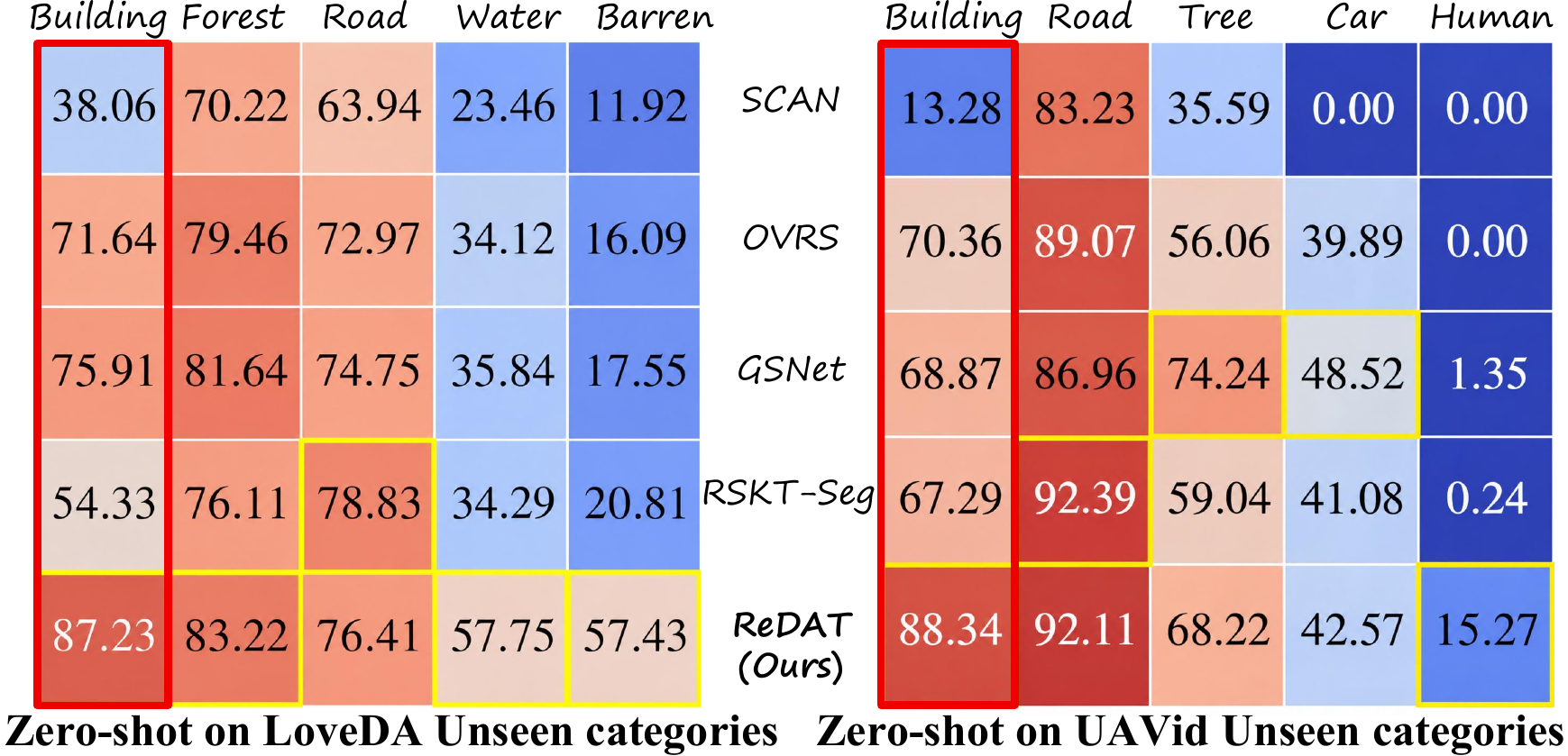}
	\captionof{figure}{Visualization of ReDAT on unseen objects across diverse scenes. Red boxes mark shared source--target objects, while yellow boxes indicate the best segmentation results. }
	\label{fig:matric}
\end{figure}

\paragraph{Significance of ReDAT for Remote Sensing Interpretation.}
As shown in Fig.~\ref{fig:matric}, we compare zero-shot segmentation of unseen categories across diverse RS scenes. ``Building” is the only shared category, while all remaining categories are unseen. ReDAT achieves superior segmentation performance on most unseen categories, notably improving the ACC for the ``human” category from 0 to 15.27\%. These results underscore the significance of transferring prior knowledge from seen to unseen RS scenes based on identified shared intrinsic cues and further demonstrate ReDAT’s strong potential for open-world RS interpretation and broader applications.

\section{Conclusion}
In this work, we observe that the geospatial concepts underlying unseen target remote sensing (RS) scenes may share latent commonalities with those learned from seen source-domain RS scenes, particularly in textures, land-cover characteristics, and object geometric structures. 
Therefore, we propose ReDAT, which leverages rich descriptive text to transfer and reorganize prior knowledge learned from seen RS scenes for unseen target RS scenes, enabling their interpretation and segmentation even on entirely unseen planetary terrains.
Across four distinct RS scene types, ReDAT consistently outperforms other state-of-the-art methods in both unknown perception and segmentation performance. 
We expect this work will inspire further research on OVRSIS for perceiving and understanding unknown scenes in open-world settings. In future work, we will extend the ReDAT paradigm to broader RS interpretation tasks, moving toward comprehensive interpretation of the unknown from the known.

\section*{Acknowledgments}
This work was supported by 
the Guangdong Science and Technology Department
(Grant No. 2025A0505000062),
the National Natural Science Foundation of China
(Grant No. 42601590),
and the Hong Kong Research Grants Council through the General Research Fund
(Grant No. 17617024),
the Fundamental Research Funds for the Central Universities
(Grant No. 2682026CX016).

\bibliography{aaai2027}

\begin{thebibliography}{31}
\providecommand{\natexlab}[1]{#1}

\bibitem[{Barsellotti et~al.(2024)Barsellotti, Amoroso, Cornia, Baraldi, and
  Cucchiara}]{barsellotti2024training}
Barsellotti, L.; Amoroso, R.; Cornia, M.; Baraldi, L.; and Cucchiara, R. 2024.
\newblock Training-free open-vocabulary segmentation with offline
  diffusion-augmented prototype generation.
\newblock In \emph{Proceedings of the IEEE/CVF Conference on Computer Vision
  and Pattern Recognition}, 3689--3698.

\bibitem[{Bousselham et~al.(2024)Bousselham, Petersen, Ferrari, and
  Kuehne}]{bousselham2024grounding}
Bousselham, W.; Petersen, F.; Ferrari, V.; and Kuehne, H. 2024.
\newblock Grounding everything: Emerging localization properties in
  vision-language transformers.
\newblock In \emph{Proceedings of the IEEE/CVF Conference on Computer Vision
  and Pattern Recognition}, 3828--3837.

\bibitem[{Cao et~al.(2025)Cao, Chen, Ma, and Yang}]{cao2025open}
Cao, Q.; Chen, Y.; Ma, C.; and Yang, X. 2025.
\newblock Open-vocabulary high-resolution remote sensing image semantic
  segmentation.
\newblock \emph{IEEE Transactions on Geoscience and Remote Sensing}.

\bibitem[{Caron et~al.(2021)Caron, Touvron, Misra, J{\'e}gou, Mairal,
  Bojanowski, and Joulin}]{caron2021emerging}
Caron, M.; Touvron, H.; Misra, I.; J{\'e}gou, H.; Mairal, J.; Bojanowski, P.;
  and Joulin, A. 2021.
\newblock Emerging properties in self-supervised vision transformers.
\newblock In \emph{Proceedings of the IEEE/CVF international conference on
  computer vision}, 9650--9660.

\bibitem[{Chen et~al.(2017)Chen, Papandreou, Kokkinos, Murphy, and
  Yuille}]{chen2017deeplab}
Chen, L.-C.; Papandreou, G.; Kokkinos, I.; Murphy, K.; and Yuille, A.~L. 2017.
\newblock Deeplab: Semantic image segmentation with deep convolutional nets,
  atrous convolution, and fully connected crfs.
\newblock \emph{IEEE transactions on pattern analysis and machine
  intelligence}, 40(4): 834--848.

\bibitem[{Cho et~al.(2024)Cho, Shin, Hong, Arnab, Seo, and Kim}]{cho2024cat}
Cho, S.; Shin, H.; Hong, S.; Arnab, A.; Seo, P.~H.; and Kim, S. 2024.
\newblock Cat-seg: Cost aggregation for open-vocabulary semantic segmentation.
\newblock In \emph{Proceedings of the IEEE/CVF Conference on Computer Vision
  and Pattern Recognition}, 4113--4123.

\bibitem[{Cuturi(2013)}]{cuturi2013sinkhorn}
Cuturi, M. 2013.
\newblock Sinkhorn distances: Lightspeed computation of optimal transport.
\newblock \emph{Advances in neural information processing systems}, 26.

\bibitem[{Dutta et~al.(2025)Dutta, Vasim, Gole, Rezatofighi, and
  Banerjee}]{dutta2025aeroseg}
Dutta, S.; Vasim, A.; Gole, S.; Rezatofighi, H.; and Banerjee, B. 2025.
\newblock Aeroseg: Harnessing sam for open-vocabulary segmentation in remote
  sensing images.
\newblock In \emph{Proceedings of the Computer Vision and Pattern Recognition
  Conference}, 2254--2264.

\bibitem[{Li et~al.(2026)Li, Dong, Zhang, Zhao, Sun, and Gao}]{li2026exploring}
Li, B.; Dong, H.; Zhang, D.; Zhao, Z.; Sun, H.; and Gao, J. 2026.
\newblock Exploring efficient open-vocabulary segmentation in the remote
  sensing.
\newblock In \emph{Proceedings of the AAAI Conference on Artificial
  Intelligence}, volume~40, 5982--5991.

\bibitem[{Li et~al.(2025{\natexlab{a}})Li, Lu, Zhang, Wang, Xie, and
  Qu}]{li2025novel}
Li, J.; Lu, Y.; Zhang, Y.; Wang, F.; Xie, Y.; and Qu, Y. 2025{\natexlab{a}}.
\newblock Novel Category Discovery with X-Agent Attention for Open-Vocabulary
  Semantic Segmentation.
\newblock In \emph{Proceedings of the 33rd ACM International Conference on
  Multimedia}, 2929--2938.

\bibitem[{Li et~al.(2025{\natexlab{b}})Li, Liu, Cao, Bai, Zhou, Meng, and
  Wang}]{li2025segearth}
Li, K.; Liu, R.; Cao, X.; Bai, X.; Zhou, F.; Meng, D.; and Wang, Z.
  2025{\natexlab{b}}.
\newblock Segearth-ov: Towards training-free open-vocabulary segmentation for
  remote sensing images.
\newblock In \emph{Proceedings of the Computer Vision and Pattern Recognition
  Conference}, 10545--10556.

\bibitem[{Li et~al.(2025{\natexlab{c}})Li, Cheng, Feng, Liu, and
  Wang}]{li2025mask}
Li, Y.; Cheng, T.; Feng, B.; Liu, W.; and Wang, X. 2025{\natexlab{c}}.
\newblock Mask-adapter: The devil is in the masks for open-vocabulary
  segmentation.
\newblock In \emph{Proceedings of the IEEE/CVF conference on computer vision
  and pattern recognition}, 14998--15008.

\bibitem[{Liu et~al.(2024)Liu, Wang, Luo, Guo, Yang, and Gao}]{10764775}
Liu, J.; Wang, Z.; Luo, F.; Guo, T.; Yang, F.; and Gao, X. 2024.
\newblock ESMS-Net: Enhancing Semantic-Mask Segmentation Network With Pyramid
  Atrousformer for Remote Sensing Image.
\newblock \emph{IEEE Transactions on Geoscience and Remote Sensing}, 62: 1--14.

\bibitem[{Lyu et~al.(2020)Lyu, Vosselman, Xia, Yilmaz, and Yang}]{lyu2020uavid}
Lyu, Y.; Vosselman, G.; Xia, G.-S.; Yilmaz, A.; and Yang, M.~Y. 2020.
\newblock UAVid: A semantic segmentation dataset for UAV imagery.
\newblock \emph{ISPRS journal of photogrammetry and remote sensing}, 165:
  108--119.

\bibitem[{Mao, Mohri, and Zhong(2023)}]{mao2023cross}
Mao, A.; Mohri, M.; and Zhong, Y. 2023.
\newblock Cross-entropy loss functions: Theoretical analysis and applications.
\newblock In \emph{International conference on Machine learning}, 23803--23828.

\bibitem[{Mukhoti et~al.(2023)Mukhoti, Lin, Poursaeed, Wang, Shah, Torr, and
  Lim}]{mukhoti2023open}
Mukhoti, J.; Lin, T.-Y.; Poursaeed, O.; Wang, R.; Shah, A.; Torr, P.~H.; and
  Lim, S.-N. 2023.
\newblock Open vocabulary semantic segmentation with patch aligned contrastive
  learning.
\newblock In \emph{Proceedings of the IEEE/CVF Conference on Computer Vision
  and Pattern Recognition}, 19413--19423.

\bibitem[{Ni et~al.(2025)Ni, Wang, Chen, Guo, Zhang, and
  Zhang}]{ni2025unigeoseg}
Ni, S.; Wang, D.; Chen, H.; Guo, H.; Zhang, N.; and Zhang, J. 2025.
\newblock UniGeoSeg: Towards Unified Open-World Segmentation for Geospatial
  Scenes.
\newblock arXiv:2511.23332.

\bibitem[{Radford et~al.(2021)Radford, Kim, Hallacy, Ramesh, Goh, Agarwal,
  Sastry, Askell, Mishkin, Clark et~al.}]{radford2021learning}
Radford, A.; Kim, J.~W.; Hallacy, C.; Ramesh, A.; Goh, G.; Agarwal, S.; Sastry,
  G.; Askell, A.; Mishkin, P.; Clark, J.; et~al. 2021.
\newblock Learning transferable visual models from natural language
  supervision.
\newblock In \emph{International conference on machine learning}, 8748--8763.

\bibitem[{Sim{\'e}oni et~al.(2025)Sim{\'e}oni, Vo, Seitzer, Baldassarre, Oquab,
  Jose, Khalidov, Szafraniec, Yi, Ramamonjisoa, Massa, Haziza, Wehrstedt, Wang,
  Darcet, Moutakanni, Sentana, Roberts, Vedaldi, Tolan, Brandt, Couprie,
  Mairal, J{\'e}gou, Labatut, and Bojanowski}]{simeoni2025dinov3}
Sim{\'e}oni, O.; Vo, H.~V.; Seitzer, M.; Baldassarre, F.; Oquab, M.; Jose, C.;
  Khalidov, V.; Szafraniec, M.; Yi, S.; Ramamonjisoa, M.; Massa, F.; Haziza,
  D.; Wehrstedt, L.; Wang, J.; Darcet, T.; Moutakanni, T.; Sentana, L.;
  Roberts, C.; Vedaldi, A.; Tolan, J.; Brandt, J.; Couprie, C.; Mairal, J.;
  J{\'e}gou, H.; Labatut, P.; and Bojanowski, P. 2025.
\newblock {DINOv3}.
\newblock arXiv:2508.10104.

\bibitem[{Stojni{\'c} et~al.(2025)Stojni{\'c}, Kalantidis, Matas, and
  Tolias}]{stojnic2025lposs}
Stojni{\'c}, V.; Kalantidis, Y.; Matas, J.; and Tolias, G. 2025.
\newblock Lposs: Label propagation over patches and pixels for open-vocabulary
  semantic segmentation.
\newblock In \emph{Proceedings of the Computer Vision and Pattern Recognition
  Conference}, 9794--9803.

\bibitem[{Tang et~al.(2024)Tang, Zhao, Huang, Xu, Wang, and Wu}]{tang2024lmseg}
Tang, H.; Zhao, Y.; Huang, Y.; Xu, M.; Wang, J.; and Wu, Q. 2024.
\newblock LMSeg: Unleashing the Power of Large-Scale Models for Open-Vocabulary
  Semantic Segmentation.
\newblock \emph{arXiv preprint arXiv:2412.00364}.

\bibitem[{Wang et~al.(2021)Wang, Zheng, Ma, Lu, and Zhong}]{wang2021loveda}
Wang, J.; Zheng, Z.; Ma, A.; Lu, X.; and Zhong, Y. 2021.
\newblock LoveDA: A remote sensing land-cover dataset for domain adaptive
  semantic segmentation.
\newblock \emph{arXiv preprint arXiv:2110.08733}.

\bibitem[{Xie et~al.(2024)Xie, Cao, Xie, Khan, and Pang}]{xie2024sed}
Xie, B.; Cao, J.; Xie, J.; Khan, F.~S.; and Pang, Y. 2024.
\newblock Sed: A simple encoder-decoder for open-vocabulary semantic
  segmentation.
\newblock In \emph{Proceedings of the IEEE/CVF conference on computer vision
  and pattern recognition}, 3426--3436.

\bibitem[{Xu et~al.(2023)Xu, Zhang, Wei, Hu, and Bai}]{xu2023side}
Xu, M.; Zhang, Z.; Wei, F.; Hu, H.; and Bai, X. 2023.
\newblock Side adapter network for open-vocabulary semantic segmentation.
\newblock In \emph{Proceedings of the IEEE/CVF conference on computer vision
  and pattern recognition}, 2945--2954.

\bibitem[{Yang et~al.(2026)Yang, Wang, Hou, and Hu}]{yang2026test}
Yang, T.; Wang, Q.; Hou, Q.; and Hu, Q. 2026.
\newblock Test-Time Multi-Prompt Adaptation for Open-Vocabulary Remote Sensing
  Image Segmentation.
\newblock In \emph{Proceedings of the IEEE/CVF Conference on Computer Vision
  and Pattern Recognition}, 10699--10709.

\bibitem[{Ye, Zhuge, and Zhang(2025)}]{ye2025towards}
Ye, C.; Zhuge, Y.; and Zhang, P. 2025.
\newblock Towards open-vocabulary remote sensing image semantic segmentation.
\newblock In \emph{Proceedings of the AAAI Conference on Artificial
  Intelligence}, volume~39, 9436--9444.

\bibitem[{Zermatten et~al.(2025)Zermatten, Castillo-Navarro, Marcos, and
  Tuia}]{zermatten2025learning}
Zermatten, V.; Castillo-Navarro, J.; Marcos, D.; and Tuia, D. 2025.
\newblock Learning transferable land cover semantics for open vocabulary
  interactions with remote sensing images.
\newblock \emph{ISPRS Journal of Photogrammetry and Remote Sensing}, 220:
  621--636.

\bibitem[{Zhang et~al.(2025)Zhang, Zhou, Huang, and Zhang}]{zhang2025tpov}
Zhang, X.; Zhou, C.; Huang, J.; and Zhang, L. 2025.
\newblock TPOV-Seg: Textually Enhanced Prompt Tuning of Vision-Language Models
  for Open-Vocabulary Remote Sensing Semantic Segmentation.
\newblock \emph{IEEE Transactions on Geoscience and Remote Sensing}.

\bibitem[{Zhang et~al.(2024)Zhang, Zhao, Guo, and Yin}]{zhang2024rs5m}
Zhang, Z.; Zhao, T.; Guo, Y.; and Yin, J. 2024.
\newblock RS5M and GeoRSCLIP: A large-scale vision-language dataset and a large
  vision-language model for remote sensing.
\newblock \emph{IEEE Transactions on Geoscience and Remote Sensing}, 62: 1--23.

\bibitem[{Zhu et~al.(2023)Zhu, Li, Chen, Fan, Mao, Jing, Liu, and
  Shen}]{zhu2023segprompt}
Zhu, M.; Li, H.; Chen, H.; Fan, C.; Mao, W.; Jing, C.; Liu, Y.; and Shen, C.
  2023.
\newblock Segprompt: Boosting open-world segmentation via category-level prompt
  learning.
\newblock In \emph{Proceedings of the IEEE/CVF International Conference on
  Computer Vision}, 999--1008.

\bibitem[{Zhu et~al.(2025)Zhu, Lao, Ji, Luo, Wu, Zhang, Ru, Wang, Chen, Yang
  et~al.}]{zhu2025skysense}
Zhu, Q.; Lao, J.; Ji, D.; Luo, J.; Wu, K.; Zhang, Y.; Ru, L.; Wang, J.; Chen,
  J.; Yang, M.; et~al. 2025.
\newblock Skysense-o: Towards open-world remote sensing interpretation with
  vision-centric visual-language modeling.
\newblock In \emph{Proceedings of the IEEE/CVF Conference on Computer Vision
  and Pattern Recognition}, 14733--14744.

\end{thebibliography}


\begin{thebibliography}{26}
\providecommand{\natexlab}[1]{#1}

\bibitem[{Bousselham et~al.(2024)Bousselham, Petersen, Ferrari, and
  Kuehne}]{bousselham2024grounding}
Bousselham, W.; Petersen, F.; Ferrari, V.; and Kuehne, H. 2024.
\newblock Grounding everything: Emerging localization properties in
  vision-language transformers.
\newblock In \emph{Proceedings of the IEEE/CVF Conference on Computer Vision
  and Pattern Recognition}, 3828--3837.

\bibitem[{Cai et~al.(2025)Cai, Jin, Hou, Guo, Wu, and Yang}]{cai2025vdd}
Cai, W.; Jin, K.; Hou, J.; Guo, C.; Wu, L.; and Yang, W. 2025.
\newblock Vdd: Varied drone dataset for semantic segmentation.
\newblock \emph{Journal of Visual Communication and Image Representation}, 109:
  104429.

\bibitem[{Cao et~al.(2025)Cao, Chen, Ma, and Yang}]{cao2025open}
Cao, Q.; Chen, Y.; Ma, C.; and Yang, X. 2025.
\newblock Open-Vocabulary High-Resolution Remote Sensing Image Semantic
  Segmentation.
\newblock \emph{IEEE Transactions on Geoscience and Remote Sensing}.

\bibitem[{Chen et~al.(2018)Chen, Wang, Lu, Chen, and Wang}]{chen2018large}
Chen, Y.; Wang, Y.; Lu, P.; Chen, Y.; and Wang, G. 2018.
\newblock Large-scale structure from motion with semantic constraints of aerial
  images.
\newblock In \emph{Chinese Conference on Pattern Recognition and Computer
  Vision (PRCV)}, 347--359.

\bibitem[{Cho et~al.(2024)Cho, Shin, Hong, Arnab, Seo, and Kim}]{cho2024catseg}
Cho, S.; Shin, H.; Hong, S.; Arnab, A.; Seo, P.~H.; and Kim, S. 2024.
\newblock CAT-Seg: Cost Aggregation for Open-Vocabulary Semantic Segmentation.
\newblock arXiv:2303.11797.

\bibitem[{Cuturi(2013)}]{cuturi2013sinkhorn}
Cuturi, M. 2013.
\newblock Sinkhorn distances: Lightspeed computation of optimal transport.
\newblock \emph{Advances in neural information processing systems}, 26.

\bibitem[{Dong et~al.(2022)Dong, Zheng, Bao, Zhang, Chen, Yang, Zeng, Zhang,
  Yuan, Chen et~al.}]{dong2022maskclip}
Dong, X.; Zheng, Y.; Bao, J.; Zhang, T.; Chen, D.; Yang, H.; Zeng, M.; Zhang,
  W.; Yuan, L.; Chen, D.; et~al. 2022.
\newblock {MaskCLIP}: Masked Self-Distillation Advances Contrastive
  Language-Image Pretraining.
\newblock arXiv:2208.12262.

\bibitem[{Garioud et~al.(2023)Garioud, Gonthier, Landrieu, De~Wit, Valette,
  Poup{\'e}e, Giordano et~al.}]{garioud2023flair}
Garioud, A.; Gonthier, N.; Landrieu, L.; De~Wit, A.; Valette, M.; Poup{\'e}e,
  M.; Giordano, S.; et~al. 2023.
\newblock FLAIR: a country-scale land cover semantic segmentation dataset from
  multi-source optical imagery.
\newblock \emph{Advances in Neural Information Processing Systems}, 36:
  16456--16482.

\bibitem[{Li et~al.(2025{\natexlab{a}})Li, Dong, Zhang, Zhao, Gao, and
  Li}]{Li2025ExploringEO}
Li, B.; Dong, H.; Zhang, D.; Zhao, Z.; Gao, J.; and Li, X. 2025{\natexlab{a}}.
\newblock Exploring Efficient Open-Vocabulary Segmentation in the Remote
  Sensing.
\newblock In \emph{AAAI Conference on Artificial Intelligence}.

\bibitem[{Li et~al.(2025{\natexlab{b}})Li, Lu, Zhang, Wang, Xie, and
  Qu}]{li2025novel}
Li, J.; Lu, Y.; Zhang, Y.; Wang, F.; Xie, Y.; and Qu, Y. 2025{\natexlab{b}}.
\newblock Novel category discovery with x-agent attention for open-vocabulary
  semantic segmentation.
\newblock In \emph{Proceedings of the 33rd ACM International Conference on
  Multimedia}, 2929--2938.

\bibitem[{Li et~al.(2025{\natexlab{c}})Li, Liu, Cao, Bai, Zhou, Meng, and
  Wang}]{li2025segearth}
Li, K.; Liu, R.; Cao, X.; Bai, X.; Zhou, F.; Meng, D.; and Wang, Z.
  2025{\natexlab{c}}.
\newblock Segearth-ov: Towards training-free open-vocabulary segmentation for
  remote sensing images.
\newblock In \emph{Proceedings of the Computer Vision and Pattern Recognition
  Conference}, 10545--10556.

\bibitem[{Liu et~al.(2024{\natexlab{a}})Liu, Zhang, Wan, Zhang, Tian, Han,
  Zhao, Liu, Zhao, and Luo}]{liu2024lusnar}
Liu, J.; Zhang, Q.; Wan, X.; Zhang, S.; Tian, Y.; Han, H.; Zhao, Y.; Liu, B.;
  Zhao, Z.; and Luo, X. 2024{\natexlab{a}}.
\newblock LuSNAR: A Lunar Segmentation, Navigation and Reconstruction Dataset
  based on Muti-sensor for Autonomous Exploration.
\newblock \emph{arXiv preprint arXiv:2407.06512}.

\bibitem[{Liu et~al.(2024{\natexlab{b}})Liu, Bai, Li, Wang, and
  Tang}]{liu2024open}
Liu, Y.; Bai, S.; Li, G.; Wang, Y.; and Tang, Y. 2024{\natexlab{b}}.
\newblock Open-vocabulary segmentation with semantic-assisted calibration.
\newblock In \emph{2024 IEEE/CVF Conference on Computer Vision and Pattern
  Recognition (CVPR)}, 3491--3500.

\bibitem[{Lyu et~al.(2020)Lyu, Vosselman, Xia, Yilmaz, and Yang}]{lyu2020uavid}
Lyu, Y.; Vosselman, G.; Xia, G.-S.; Yilmaz, A.; and Yang, M.~Y. 2020.
\newblock UAVid: A semantic segmentation dataset for UAV imagery.
\newblock \emph{ISPRS journal of photogrammetry and remote sensing}, 165:
  108--119.

\bibitem[{Rahnemoonfar et~al.(2021)Rahnemoonfar, Chowdhury, Sarkar, Varshney,
  Yari, and Murphy}]{rahnemoonfar2021floodnet}
Rahnemoonfar, M.; Chowdhury, T.; Sarkar, A.; Varshney, D.; Yari, M.; and
  Murphy, R.~R. 2021.
\newblock Floodnet: A high resolution aerial imagery dataset for post flood
  scene understanding.
\newblock \emph{IEEE Access}, 9: 89644--89654.

\bibitem[{Rottensteiner et~al.(2014)Rottensteiner, Sohn, Gerke, and
  Wegner}]{rottensteiner2014isprs}
Rottensteiner, F.; Sohn, G.; Gerke, M.; and Wegner, J.~D. 2014.
\newblock ISPRS semantic labeling contest.
\newblock \emph{ISPRS: Leopoldsh{\"o}he, Germany}, 1(4): 4.

\bibitem[{Shao, Yang, and Zhou(2018)}]{shao2018performance}
Shao, Z.; Yang, K.; and Zhou, W. 2018.
\newblock Performance evaluation of single-label and multi-label remote sensing
  image retrieval using a dense labeling dataset.
\newblock \emph{Remote Sensing}, 10(6): 964.

\bibitem[{Swan et~al.(2021)Swan, Atha, Leopold, Gildner, Oij, Chiu, and
  Ono}]{swan2021ai4mars}
Swan, R.~M.; Atha, D.; Leopold, H.~A.; Gildner, M.; Oij, S.; Chiu, C.; and Ono,
  M. 2021.
\newblock AI4MARS: A Dataset for Terrain-Aware Autonomous Driving on Mars.
\newblock In \emph{Proceedings of the IEEE/CVF Conference on Computer Vision
  and Pattern Recognition Workshops}, 1982--1991.

\bibitem[{Wang et~al.(2023)Wang, Zhang, Du, Xu, Liu, Tao, and
  Zhang}]{wang2023samrs}
Wang, D.; Zhang, J.; Du, B.; Xu, M.; Liu, L.; Tao, D.; and Zhang, L. 2023.
\newblock Samrs: Scaling-up remote sensing segmentation dataset with segment
  anything model.
\newblock \emph{Advances in Neural Information Processing Systems}, 36:
  8815--8827.

\bibitem[{Wang et~al.(2021)Wang, Zheng, Ma, Lu, and
  Zhong}]{BENCHMARKS2021_4e732ced}
Wang, J.; Zheng, Z.; Ma, A.; Lu, X.; and Zhong, Y. 2021.
\newblock LoveDA: A Remote Sensing Land-Cover Dataset for Domain Adaptive
  Semantic Segmentation.
\newblock In Vanschoren, J.; and Yeung, S., eds., \emph{Proceedings of the
  Neural Information Processing Systems Track on Datasets and Benchmarks},
  volume~1. Curran Associates, Inc.

\bibitem[{Xia et~al.(2018)Xia, Bai, Ding, Zhu, Belongie, Luo, Datcu, Pelillo,
  and Zhang}]{Xia_2018_CVPR}
Xia, G.-S.; Bai, X.; Ding, J.; Zhu, Z.; Belongie, S.; Luo, J.; Datcu, M.;
  Pelillo, M.; and Zhang, L. 2018.
\newblock DOTA: A Large-Scale Dataset for Object Detection in Aerial Images.
\newblock In \emph{The IEEE Conference on Computer Vision and Pattern
  Recognition (CVPR)}.

\bibitem[{Xia et~al.(2023)Xia, Yokoya, Adriano, and
  Broni-Bediako}]{xia2023openearthmap}
Xia, J.; Yokoya, N.; Adriano, B.; and Broni-Bediako, C. 2023.
\newblock Openearthmap: A benchmark dataset for global high-resolution land
  cover mapping.
\newblock In \emph{2023 IEEE/CVF Winter Conference on Applications of Computer
  Vision (WACV)}, 6243--6253.

\bibitem[{Xie et~al.(2024)Xie, Cao, Xie, Khan, and Pang}]{xie2024sed}
Xie, B.; Cao, J.; Xie, J.; Khan, F.~S.; and Pang, Y. 2024.
\newblock SED: A Simple Encoder-Decoder for Open-Vocabulary Semantic
  Segmentation.
\newblock In \emph{Proceedings of the IEEE/CVF Conference on Computer Vision
  and Pattern Recognition}.

\bibitem[{Xu et~al.(2023)Xu, Zhang, Wei, Hu, and Bai}]{xu2023san}
Xu, M.; Zhang, Z.; Wei, F.; Hu, H.; and Bai, X. 2023.
\newblock SAN: Side adapter network for open-vocabulary semantic segmentation.
\newblock \emph{IEEE Transactions on Pattern Analysis and Machine
  Intelligence}, 45(12): 15546--15561.

\bibitem[{Ye, Zhuge, and Zhang(2025)}]{ye2025GSNet}
Ye, C.; Zhuge, Y.; and Zhang, P. 2025.
\newblock Towards Open-Vocabulary Remote Sensing Image Semantic Segmentation.
\newblock In \emph{Proceedings of the AAAI Conference on Artificial
  Intelligence}.

\bibitem[{Ye et~al.(2025)Ye, Dong, Xia, Sun, Zhu, Huang, and
  Wei}]{ye2025differential}
Ye, T.; Dong, L.; Xia, Y.; Sun, Y.; Zhu, Y.; Huang, G.; and Wei, F. 2025.
\newblock Differential Transformer.
\newblock In \emph{International Conference on Learning Representations}.

\end{thebibliography}

\end{document}


\onecolumn
\raggedbottom

\begin{center}
  {\LARGE\bfseries Appendix: Supplementary Materials for ReDAT\par}
  \vspace{5pt}

\end{center}

\section*{Supplementary Material Overview}

This document provides supplementary material for the main paper, “ReDAT: Reasoning-Enriched Description-Anchored Transfer for Open-Vocabulary Remote Sensing (RS) Scene Segmentation.” This appendix aims to provide comprehensive details to ensure the full reproducibility of our work and offer deeper insights into our methodology and findings. Specifically, we provide further details on several modules, describe the dataset characteristics and implementation settings, and present additional experimental results. The appendix is organized as follows:

\begin{itemize}
	\item \textbf{$\S$ Appendix A}: provides additional architectural and formulation details of Semantically Anchored Visual Transfer (SAVT), including detailed equations and a framework diagram. Analyses of several hyperparameters are presented.
	
	\item \textbf{$\S$ Appendix B}: documents the 14 remote sensing datasets, including detailed dataset descriptions, training settings, evaluation metrics, and additional implementation details.
	
	\item \textbf{$\S$ Appendix C}: details Multi-Expert Reasoning Description Synthesis (MRDS), including the specific prompts and generated descriptions associated with different expert roles.
	
	\item \textbf{$\S$ Appendix D}: presents more rigorous ablation studies and provides an in-depth analysis of the results.
	
	\item \textbf{$\S$ Appendix E}: provides intuitive visual comparisons of different methods across diverse RS scenes.
	
	\item \textbf{$\S$ Appendix F}: concludes with a discussion of the overall work and its limitations.
\end{itemize}

\appendix

\section{Semantically Anchored Visual Transfer Details}
\subsection{Detailed Formulation of Semantically Anchored Visual Transfer}
\label{app:savt}
\begin{figure}[h]
	\centering
	\includegraphics[width=1\textwidth]{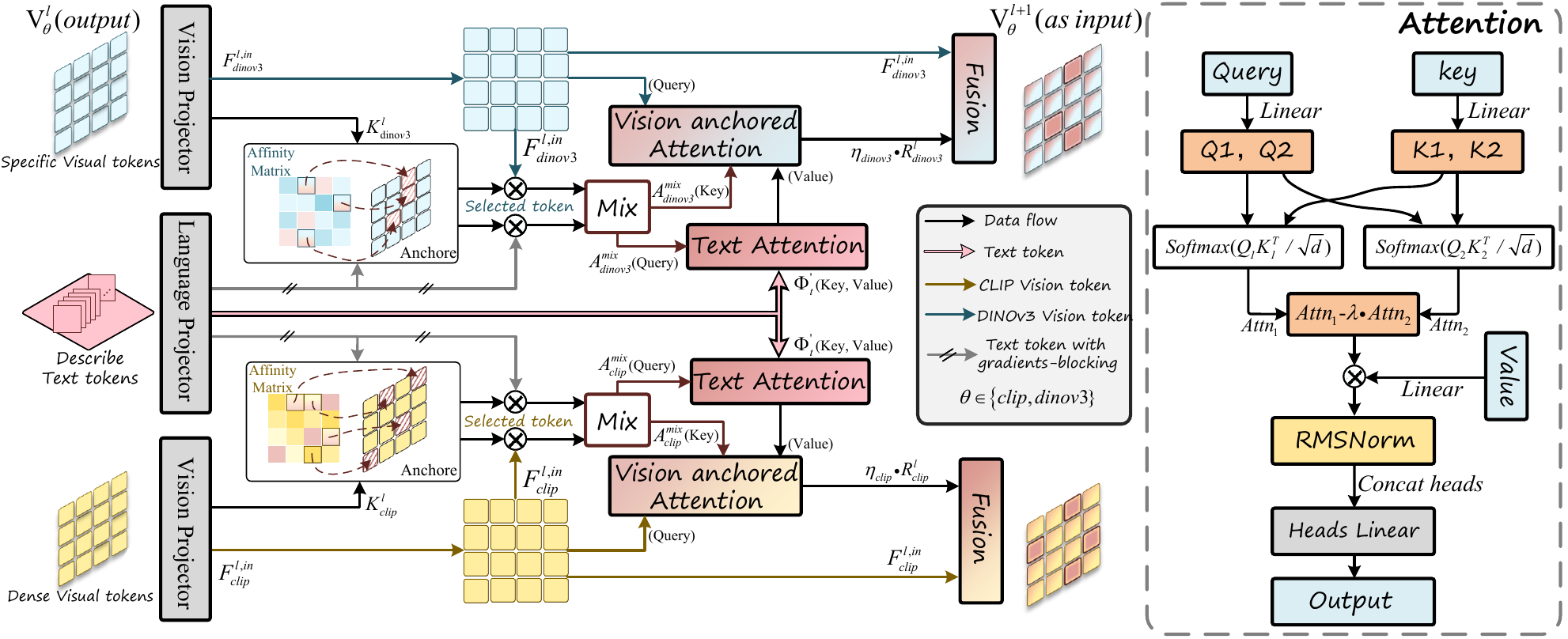}
	\captionof{figure}{SAVT in the CLIP and DINOv3 branches (left) and its differential attention mechanism (right).}
	\label{fig:SAVT}
\end{figure}

SAVT aims to transfer the capability of grounding language-described attributes, rather than directly copying source-category visual prototypes. Given MRDS descriptions of target geospatial categories, SAVT uses their textual semantics to identify insufficiently aligned visual evidence and reorganize intermediate representations. Let $\theta\in {\{clip,dinov3\}}$ denote a visual encoding branch $\mathrm{V}_{\theta}^{l}$. At layer $l$, the encoder output is written as
\begin{equation}
		\mathrm{Z}_{\theta}^{l,\mathrm{in}}
	=\mathrm{V}_{\theta}^{l}(output),
	\qquad
	Z_{\theta}^{l,\mathrm{in}}
	=[Z_{\theta,\mathrm{pre}}^{l,\mathrm{in}};F_{\theta}^{l,\mathrm{in}}],
\end{equation}
where $F_{\theta}^{l,\mathrm{in}}$ denote the spatial visual tokens before and after the current encoder block, respectively. The prefix tokens are retained without modification.

For $N_c$ category descriptions with $P$ textual realizations, the branch-specific textual anchors are obtained as
\begin{equation}
	\Phi'_t
	=P_{\theta}^{t}
	\left(\operatorname{Mean}_{P}(\Phi_t)\right),
	\qquad
	\Phi'_t\in\mathbb{R}^{B\times N_c\times D_{\theta}},
\end{equation}
where $\Phi_t$ denotes the MRDS description features and $P_{\theta}^{t}$ projects them into the visual space of branch $\theta$. This projection makes the same descriptions comparable with visual tokens from different representation spaces.
The existing attention projection of layer $l$ is reused to obtain
\begin{equation}
	[Q_{\theta}^{l},K_{\theta}^{l},V_{\theta}^{l}]
	=P_{\theta}^{qkv,l}(F_{\theta}^{l,\mathrm{in}}).
\end{equation}

The visual Keys and textual anchors construct the cross-modal affinity matrix
\begin{equation}
	S_{\theta}^{0}
	=\operatorname{Norm}(K_{\theta}^{l})
	\operatorname{Norm}(\Phi'_t)^{\top}.
\end{equation}
Each entry of $S_{\theta}^{0}$ measures the semantic compatibility between a spatial visual token and a category description. During training, Sinkhorn optimal transport~\cite{cuturi2013sinkhorn,li2025novel} introduces balanced competition between visual positions and textual anchors:
\begin{equation}
	\Pi_{\theta}
	=\operatorname{Sinkhorn}(K_{\theta}^{l},\Phi'_t),
	\quad
	S_{\theta}
	=
	\begin{cases}
		S_{\theta}^{0}\odot\Pi_{\theta}, & \mathrm{training},\\
		S_{\theta}^{0}, & \mathrm{inference}.
	\end{cases}
\end{equation}
This calibration prevents dominant categories or repeated remote-sensing textures from monopolizing the matching space and provides more discriminative evidence for anchor selection.

SAVT first identifies the $m$ categories most compatible with the current scene and then locates $n$ under-aligned positions for each selected category:
\begin{equation}
	g_{\theta}
	=\operatorname{Mean}_{\mathrm{pos}}(S_{\theta}),
	\quad
	\mathcal{C}_{\theta}^{+}
	=\operatorname{Top}_{m}(g_{\theta}),
	\quad
	I_{\theta}
	=\operatorname{Bottom}_{n}
	(S_{\theta}\mid\mathcal{C}_{\theta}^{+}).
\end{equation}
The scene-level selection excludes categories with little global evidence, while the position-level selection concentrates the transfer on class-conditioned regions that remain insufficiently aligned. These positions are considered under-aligned candidates rather than guaranteed foreground regions.

The corresponding visual Values are gathered as visual anchors:
\begin{equation}
	A_{\theta}
	=D_{\theta}\odot
	\operatorname{SG}
	\left[
	\operatorname{Gather}(V_{\theta}^{l},I_{\theta})
	\right],
\end{equation}
where $\operatorname{SG}$ stops gradients through discrete selection and $D_{\theta}$ is a duplicate-suppression mask. It removes positions repeatedly selected by different categories, thereby reducing ambiguous anchoring. At this stage, $A_{\theta}$ remains purely visual, while textual semantics only determine which visual tokens are selected.

To reduce sensitivity to isolated local tokens, SAVT collects the positively related textual and visual context of each anchor:
\begin{equation}
	M_{\theta}^{t}
	=\operatorname{SG}
	\left[\mathbb{I}(\Phi'_tA_{\theta}^{\top}>0)\right],
	\quad
	M_{\theta}^{v}
	=\operatorname{SG}
	\left[
	\mathbb{I}
	(F_{\theta}^{l,\mathrm{out}}A_{\theta}^{\top}>0)
	\right].
\end{equation}
The resulting contexts are aggregated through mask-guided pooling:
\begin{equation}
	\bar{T}_{\theta}
	=P_{\theta}^{\mathrm{pool}}
	\left[\operatorname{Pool}(\Phi'_t,M_{\theta}^{t})\right],
	\quad
	\bar{F}_{\theta}
	=P_{\theta}^{\mathrm{pool}}
	\left[
	\operatorname{Pool}
	(F_{\theta}^{l,\mathrm{in}},M_{\theta}^{v})
	\right].
\end{equation}
Here, $\operatorname{Pool}$ denotes normalized averaging over the positions activated by the corresponding binary mask. The visual anchors are then enhanced by
\begin{equation}
	A_{\theta}^{\mathrm{mix}}
	=A_{\theta}
	+\gamma_{\theta}\bar{T}_{\theta}
	+\bar{F}_{\theta},
	\qquad
	\gamma_{\theta}
	=e^{\gamma_{\theta}^{1}}
	-e^{\gamma_{\theta}^{2}}
	+\gamma_{0}.
\end{equation}
Consequently, each anchor combines its original local evidence, compatible textual semantics, and structurally related visual context. This converts isolated under-aligned tokens into context-aware anchoring points for geospatial knowledge transfer.

Transfer is subsequently performed through two-stage differential cross-attention:
\begin{equation}
	A_{\theta}^{t}
	=A_{\theta}^{\mathrm{mix}}
	+\operatorname{LN}_{1}
	\left[
	\operatorname{DiffAttn}
	(A_{\theta}^{\mathrm{mix}},\Phi'_t,\Phi'_t)
	\right],
\end{equation}
\begin{equation}
	R_{\theta}^{l}
	=F_{\theta}^{l,\mathrm{in}}
	+\operatorname{LN}_{2}
	\left[
	\operatorname{DiffAttn}
	(F_{\theta}^{l,\mathrm{in}},
	A_{\theta}^{\mathrm{mix}},
	A_{\theta}^{t})
	\right].
\end{equation}
The first Differential attention \cite{ye2025differential} uses visual anchors as Queries and descriptions as Keys and Values, injecting textual semantics into the selected evidence. The second uses all visual tokens as Queries and the text-conditioned anchors as transferred Values. It propagates description-guided semantics from sparse anchoring points to the complete visual representation without directly replacing visual tokens with text tokens.

For two attention maps $Attn_1$ and $Attn_2$, differential attention is formulated as
\begin{equation}
	Attn_i=\operatorname{Softmax}
	\left(\frac{Q_iK_i^{\top}}{\sqrt{d}}\right),
	\quad
	\lambda
	=e^{\lambda_{q1}^{\top}\lambda_{k1}}
	-e^{\lambda_{q2}^{\top}\lambda_{k2}}
	+\lambda_0,
\end{equation}
\begin{equation}
	\operatorname{DiffAttn}(Q,K,V)
	=(1-\lambda_0)
	\operatorname{RMSNorm}
	\left[(Attn_1-\lambda Attn_2)V\right].
\end{equation}
The subtractive attention suppresses shared or distracting activations, which is particularly useful for repeated textures, large homogeneous regions, and visually similar land-cover categories in overhead imagery.

Finally, the transfer response is fused with the original layer output and returned to the encoder hierarchy:
\begin{equation}
	\widehat{F}_{\theta}^{l}
	=F_{\theta}^{l,\mathrm{in}}
	+\eta_{\theta}R_{\theta}^{l},
	\quad
	\widehat{Z}_{\theta}^{l}
	=[Z_{\theta,\mathrm{pre}}^{l,\mathrm{in}};
	\widehat{F}_{\theta}^{l}],
	\quad
	{\mathrm{V}}_{\theta}^{l+1}(\hat{Z}_\theta^{l}:as\ input) 
\end{equation}
where $\eta_{\theta}$ is a learnable transfer scale. The output ${\mathrm{V}}_{\theta}^{l+1}$ remains a standard visual-token sequence, preserving compatibility with the original encoder while incorporating description-guided semantics.

\subsection{Effect of Anchor Selection in SAVT}
The implementation uses $(m,n)=(5,80)$ during training to expose the model to diverse under-aligned evidence. SAVT is activated after $5{,}000$ warm-up iterations. Selection indices and binary masks are gradient-blocked, whereas context projection, differential attention, and residual fusion remain trainable. Overall, SAVT determines which category semantics are plausible, locates where their grounding is insufficient, and transfers source-learned grounding capability to reorganize target-scene visual representations.

\begin{figure}[htbp]
	\centering
	\includegraphics[width=0.8\textwidth]{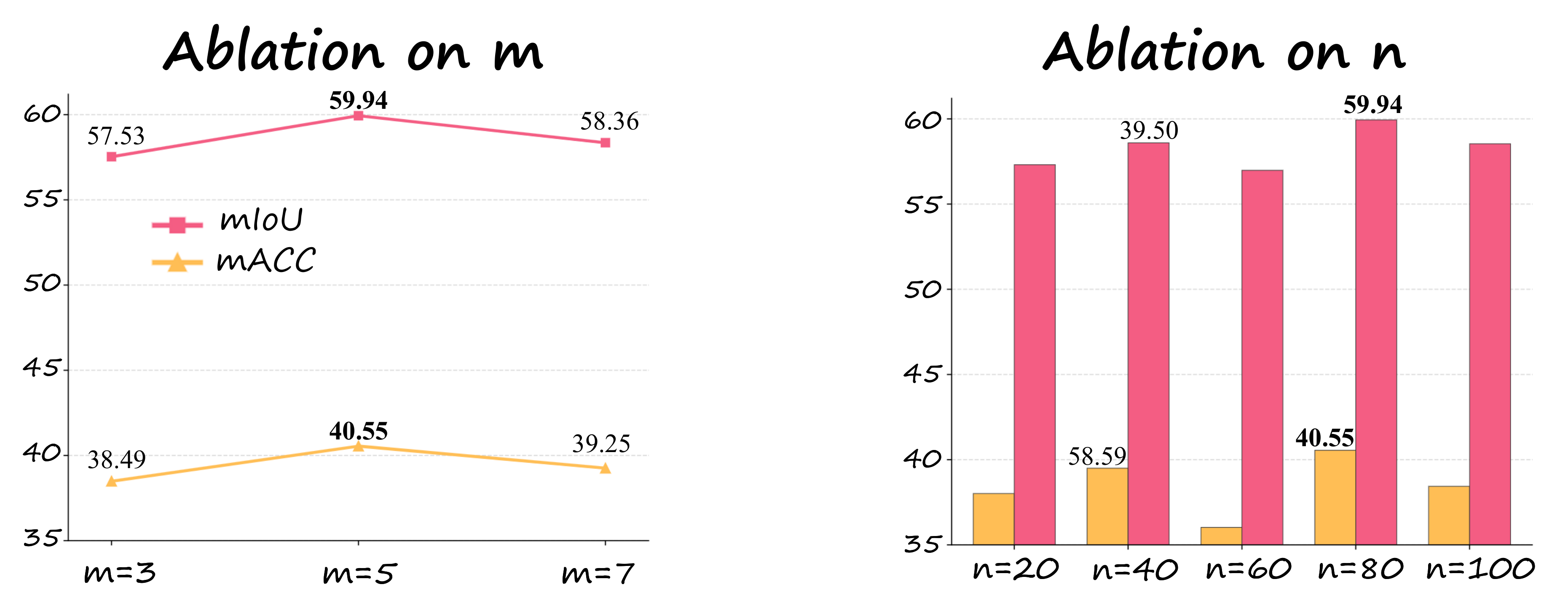}
	\captionof{figure}{Effects of varying the number of categories $m$ (left) and positions per category $n$ (right) on mIoU and mACC.}
	\label{fig:Ab_mn}
\end{figure}

Figure~\ref{fig:Ab_mn} shows how segmentation performance varies with the number of selected categories $m$ and the number of under-aligned visual positions per category $n$. Together, these parameters determine which categories contribute to transfer and how much visual evidence SAVT selects for each category.

\section{Experimental Details}

\subsection{Dataset Details}

\subsubsection{Natural Geospatial Scenes}
\leavevmode\par 
\leavevmode\par 
\noindent\textbf{- OpenEarthMap.}
OpenEarthMap~\cite{xia2023openearthmap} contains worldwide satellite and aerial imagery with a ground
sampling distance of 0.25--0.5\,m. It defines eight
foreground land-cover classes and one background class. Following the adopted
configuration, the imagery is represented as non-overlapping
$512\times512$ patches, producing 9,086 training images and 1,515 validation
images. OpenEarthMap is alternately used as a source training dataset and an
unseen target dataset.

\noindent\textbf{- DLRSD.}
DLRSD~\cite{shao2018performance} contains diverse land-cover scenes and geospatial objects annotated with
17 semantic classes. The processed dataset
contains 7,002 RGB images of size $256\times256$, with 5,601 images for
source-domain training and 1,401 for validation. DLRSD is alternately used as
a source training dataset and an unseen target dataset.

\noindent\textbf{- LoveDA.}
LoveDA~\cite{BENCHMARKS2021_4e732ced} is constructed from 0.3\,m Google Earth imagery and covers both urban
and rural areas. Its registered target split comprises
2,522 images, each with a spatial size of $1024\times1024$ pixels. Following
the current implementation, we evaluate seven classes: background, building,
road, water, barren, forest, and agriculture.

\noindent\textbf{- Potsdam.}
Potsdam~\cite{rottensteiner2014isprs} is an urban semantic segmentation dataset from the ISPRS 2D Semantic
Labeling benchmark, with a ground sampling distance of
5\,cm. It comprises five foreground classes and one
clutter/background class. Following the adopted preprocessing protocol, the
target-domain evaluation set comprises 20,102 patches, each with a spatial size
of $256\times256$ pixels.

\noindent\textbf{- iSAID.}
iSAID~\cite{Xia_2018_CVPR} is derived primarily from Google Earth, JL-1, and GF-2 imagery and
shares its source images with DOTA-v1.0. It comprises
15 fine-grained aerial-object classes. Following the adopted preprocessing
protocol, the training and validation splits comprise 18,076 and 6,363
patches, respectively, each with a spatial size of $256\times256$ pixels.
Only the validation split is used for target-domain evaluation.

\noindent\textbf{- FLAIR.}
FLAIR~\cite{garioud2023flair} provides country-scale aerial imagery with substantial geographic,
seasonal, and appearance variation. Evaluation follows
the GSNet protocol on 12 land-cover classes across 15,700 test images at
$512\times512$ resolution, ignoring the generic \emph{other} label.

\noindent\textbf{- Vaihingen.}
Vaihingen~\cite{rottensteiner2014isprs} is another urban dataset from the ISPRS 2D Semantic Labeling
benchmark and has a ground sampling distance of
9\,cm. It comprises five foreground classes and one
clutter/background class. The adopted split comprises 2,254 patches at
$256\times256$ resolution.

\subsubsection{Airborne Land-Cover Scenes}
\leavevmode\par 
\leavevmode\par 
\noindent\textbf{- UAVid.}
UAVid~\cite{lyu2020uavid} consists of high-resolution UAV video sequences captured from oblique
views in urban environments. It provides
$3840\times2160$ frames annotated with eight semantic classes. The local
registered collection contains 270 labeled frames, which are treated as
independent target images without exploiting temporal relations.

\noindent\textbf{- FAST.}
FAST~\cite{wang2023samrs} is derived from the SAMRS benchmark and comprises fine-grained aircraft,
vehicle, ship, and sports-field objects. It defines 37
semantic classes. Its validation split comprises 3,207 images at
$600\times600$ resolution and serves as the target-domain evaluation set.

\noindent\textbf{- VDD.}
VDD~\cite{cai2025vdd} contains UAV imagery acquired over urban, rural, and natural environments
under diverse viewpoints and illumination conditions. It
contains seven semantic classes. All 400 high-resolution
$4000\times3000$ images are used for evaluation.

\noindent\textbf{- UDD5.}
UDD5~\cite{chen2018large} contains nadir-view urban UAV images annotated with five semantic
classes. The original images have a resolution of
$4000\times3000$. Following the adopted protocol, its 40-image validation
split is used for target-domain evaluation.

\subsubsection{Disaster-Area Scenes}
\leavevmode\par 
\leavevmode\par 
\noindent\textbf{- FloodNet.}
FloodNet~\cite{rahnemoonfar2021floodnet} comprises high-resolution UAV imagery acquired after Hurricane
Harvey for post-disaster scene understanding.
It distinguishes flooded and non-flooded buildings and roads, together with
water, trees, vehicles, pools, and grass. Following GSNet, evaluation uses
898 validation/test images at $4000\times3000$ resolution across nine semantic
classes, excluding the ambiguous background label.

\subsubsection{Unseen Planetary Scenes}
\leavevmode\par 
\leavevmode\par 
\noindent\textbf{- LuSNAR.}
LuSNAR ~\cite{liu2024lusnar} is a multi-scene lunar simulation benchmark designed for autonomous
exploration. Its registered evaluation set comprises
4,419 images at $1024\times1024$ resolution across five semantic classes:
lunar regolith, impact crater, rock, mountain, and sky. We select
Moon\_3, Moon\_6, and Moon\_9 as the validation scenes. LuSNAR is used
exclusively as an entirely unseen target domain.

\noindent\textbf{- AI4Mars.}
AI4Mars~\cite{swan2021ai4mars} contains real rover imagery of the Martian
surface. The evaluation set contains 966 valid
$1024\times1024$ image--mask pairs and four terrain classes: soil, bedrock,
sand, and big rock. Void pixels are ignored, and AI4Mars contributes no
images, labels, or category supervision during source-domain training.
\subsection{Implementation Details}

\paragraph{Training configuration.}
ReDAT is implemented using PyTorch and Detectron2. We employ CLIP ViT-L/14@336 and a frozen DINOv3 ViT-L/16 as the visual encoders. The CLIP attention parameters are fine-tuned with a learning rate of $2\times10^{-6}$, while the remaining trainable modules are optimized using AdamW with an initial learning rate of $2\times10^{-4}$, a weight decay of $1\times10^{-4}$, and cosine learning-rate decay. Training images are resized and randomly cropped to $384\times384$, followed by color augmentation and random horizontal flipping. We train each source-domain model for 40,000 iterations with a batch size of 4 using cross-entropy loss. SAVT is inserted into blocks $\{5,11,17,23\}$. During training, SAVT selects $m=5$ categories and $n=80$ under-aligned visual positions per category. SAVT and RCCR are activated after a 5,000-iteration warm-up, and the RCCR calibration strength is set to $0.25$. We apply rotations of ${0^\circ,90^\circ,180^\circ,270^\circ}$ to expose SAVT to multiple orientations, enabling more comprehensive transfer and reorganization of visual representations. The number of refinement blocks is set to 3 for DLRSD and 2 for OpenEarthMap. We perform source-domain validation and save checkpoints every 5,000 iterations, while all cross-domain results are obtained using the final 40,000-iteration checkpoint. Training is conducted on a single NVIDIA A800 GPU with 80\,GB memory.

\paragraph{Inference configuration.}
The trained source-domain model requires no target-domain fine-tuning or parameter calibration and is directly applied to each target dataset for zero-shot semantic segmentation. We employ neither multi-scale test-time augmentation nor sliding-window inference. The predicted class scores are restored to the original image resolution via bilinear interpolation, and an argmax operation is performed along the class dimension to obtain the final semantic labels. Performance is evaluated using mIoU and mACC.

\paragraph{Caption generation.}
MRDS descriptions are generated offline using Qwen2.5-VL-3B. For each category, semantic masks are used to select a set of original reference images containing that category. MRDS follows a three-stage perception--review--decision procedure: the perception expert proposes a category description, the review expert checks its visual grounding and inter-class ambiguity, and the decision expert produces the final semantic anchor. Through prompt design, we prevent overly lengthy descriptions and require the generated texts to incorporate the information illustrated in Fig.~1, including object categories, morphological structures, distribution patterns, and contextual relationships. The resulting descriptions are stored as JSON files and directly encoded by the CLIP text encoder during segmentation; therefore, no multimodal language model is invoked during training or inference.

\subsection{Compared Methods}
We select eight representative methods to cover both generic OVSS and RS-specific OVRSIS paradigms. SCAN~\cite{liu2024open} and SAN~\cite{xu2023san} represent semantic calibration and region recognition, while CAT-Seg~\cite{cho2024catseg} and SED~\cite{xie2024sed} employ cost aggregation and hierarchical decoding. X-Agent~\cite{li2025novel} explores latent unseen semantics, whereas OVRS~\cite{cao2025open}, GSNet~\cite{ye2025GSNet}, and RSKT-Seg~\cite{Li2025ExploringEO} address RS-specific rotation, scale variation, and domain knowledge. This diverse comparison examines whether ReDAT remains effective across different localization and representation-transfer paradigms. All methods are separately trained on DLRSD and OpenEarthMap and evaluated on identical target splits. ViT-L is used except for SED, which retains ConvNeXt-L, while other settings follow the official implementations.

\subsection{Evaluation Metrics}

Let $K$ denote the number of valid semantic classes, with
$k\in\{1,\ldots,K\}$ denoting a class index. For class $k$,
$\mathrm{TP}_k$, $\mathrm{FP}_k$, and $\mathrm{FN}_k$ denote the
numbers of true-positive, false-positive, and false-negative pixels,
respectively. The number of ground-truth pixels belonging to class
$k$ is
\begin{equation}
	n_k=\mathrm{TP}_k+\mathrm{FN}_k.
\end{equation}
Pixels assigned to ignored or void labels are excluded from all metric
calculations.

\paragraph{Metrics Reported in the Main Paper.}
In the main paper, we adopt mean Intersection over Union (mIoU) and
mean class accuracy (mACC) as the primary evaluation metrics:
\begin{equation}
	\begin{aligned}
		\mathrm{mIoU}
		=\frac{1}{K}\sum_{k=1}^{K}
		\frac{\mathrm{TP}_k}
		{\mathrm{TP}_k+\mathrm{FP}_k+\mathrm{FN}_k},
		\qquad
		\mathrm{mACC}
		=\frac{1}{K}\sum_{k=1}^{K}
		\frac{\mathrm{TP}_k}
		{\mathrm{TP}_k+\mathrm{FN}_k}.
	\end{aligned}
\end{equation}
Mean-mIoU and Mean-mACC denote the average mIoU and mACC across all
target datasets, respectively.

\paragraph{Additional Metrics Reported in the Supplementary Material.}
To provide a more comprehensive comparison, we additionally report
frequency-weighted Intersection over Union (fwIoU) and pixel accuracy
(pACC) in the supplementary material:
\begin{equation}
	\begin{aligned}
		\mathrm{fwIoU}
		=\sum_{k=1}^{K}
		\frac{n_k}{\sum_{i=1}^{K}n_i}
		\frac{\mathrm{TP}_k}
		{\mathrm{TP}_k+\mathrm{FP}_k+\mathrm{FN}_k},
		\qquad
		\mathrm{pACC}
		=\frac{\sum_{k=1}^{K}\mathrm{TP}_k}
		{\sum_{k=1}^{K}n_k}.
	\end{aligned}
\end{equation}
The fwIoU accounts for class frequency, while pACC measures the
overall proportion of correctly classified pixels. Higher values
indicate better segmentation performance for all metrics.

\section{Multi-Expert Reasoning Description Synthesis}
\paragraph{Multi-expert prompt design.}
The three MRDS experts share the same multimodal language model and differ only in their role-specific instructions. For each class $c$, the same reference-image set $\mathcal{I}_c$ is provided to all three stages. Each multimodal request is organized as a sequence of RGB reference images followed by the corresponding textual prompt; semantic masks are used only for reference retrieval and are not provided to the language model.

The \emph{perception expert} is prompted as a remote sensing category specialist. It receives the target class, the dataset-specific reference-image set, and user requirements, and is instructed to describe the class’s discriminative overhead appearance, texture, geometry, spatial distribution, and typical location, producing an initial candidate description $\widetilde{D}_c$. The \emph{review expert} acts as a strict caption-quality inspector. In addition to the same visual references and class vocabulary, it receives $\widetilde{D}_c$ and evaluates its visual grounding, category specificity, conciseness, and possible confusion with other classes. Its output contains a retain/discard decision and a concise revision suggestion $F_c$. Finally, the \emph{decision expert} receives the reference images, class vocabulary, the perception expert’s response, and the review expert’s assessment and revision feedback, and synthesizes them into the final description $D_c$.

The sequential prompting process can be written as
\begin{equation}
	\widetilde{D}_c =
	E_{\mathrm{per}}(\mathcal{I}_c,c,\mathcal{C},Q),\quad
	F_c =
	E_{\mathrm{rev}}(\mathcal{I}_c,c,\mathcal{C},\widetilde{D}_c),\quad
	D_c =
	E_{\mathrm{dec}}(\mathcal{I}_c,c,\mathcal{C},
	\widetilde{D}_c,F_c),
\end{equation}
where $\mathcal{C}$ is the complete dataset vocabulary and $Q$ represents the user-specified description requirements. The final prompt requires a comprehensive, class-centric description that characterizes the category's visual appearance, spatial distribution, and typical context in overhead imagery.

\subsubsection{Role-Specific Prompts for Multi-Expert Reasoning Description Synthesis}

\begin{figure}[htbp]
	\centering
	\includegraphics[width=0.8\textwidth]{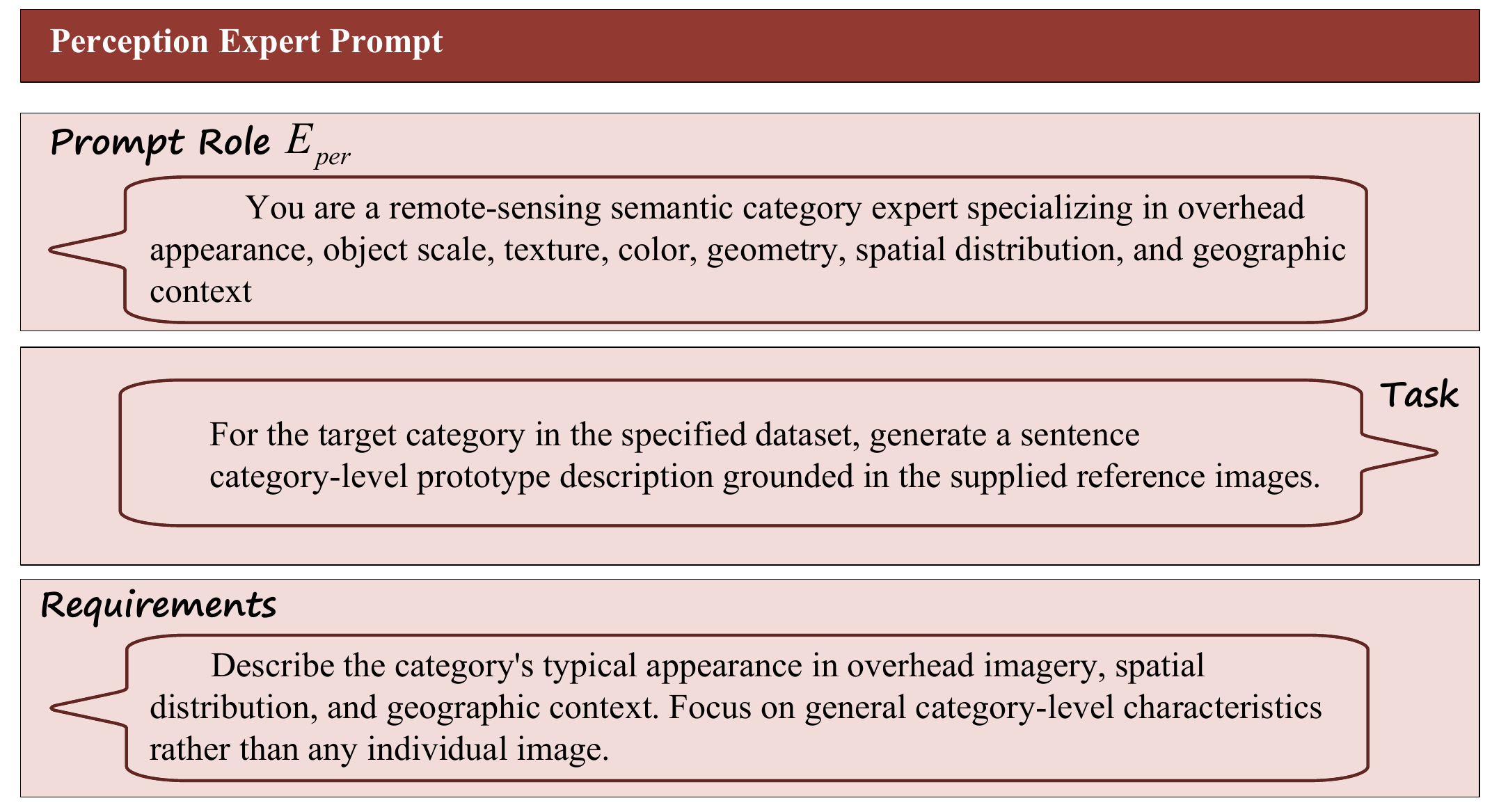}
	\captionof{figure}{Prompt for the MRDS perception expert to draft a category description from reference images.}
	\label{fig:Eper}
\end{figure}

\begin{figure}[htbp]
	\centering
	\includegraphics[width=0.8\textwidth]{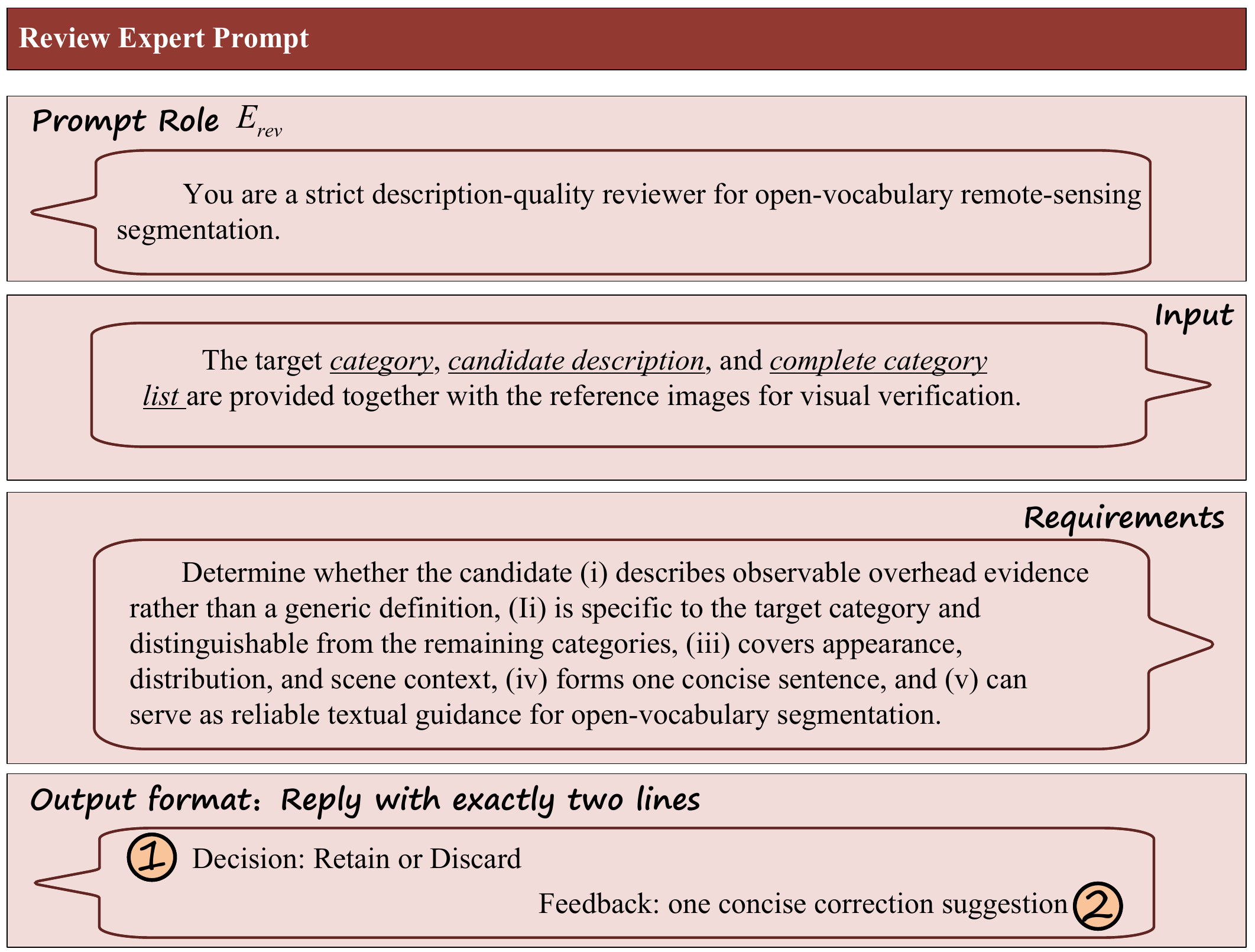}
	\captionof{figure}{Prompt for the MRDS review expert to check visual grounding and category specificity.}
	\label{fig:Erev}
\end{figure}

\begin{figure}[htbp]
	\centering
	\includegraphics[width=0.8\textwidth]{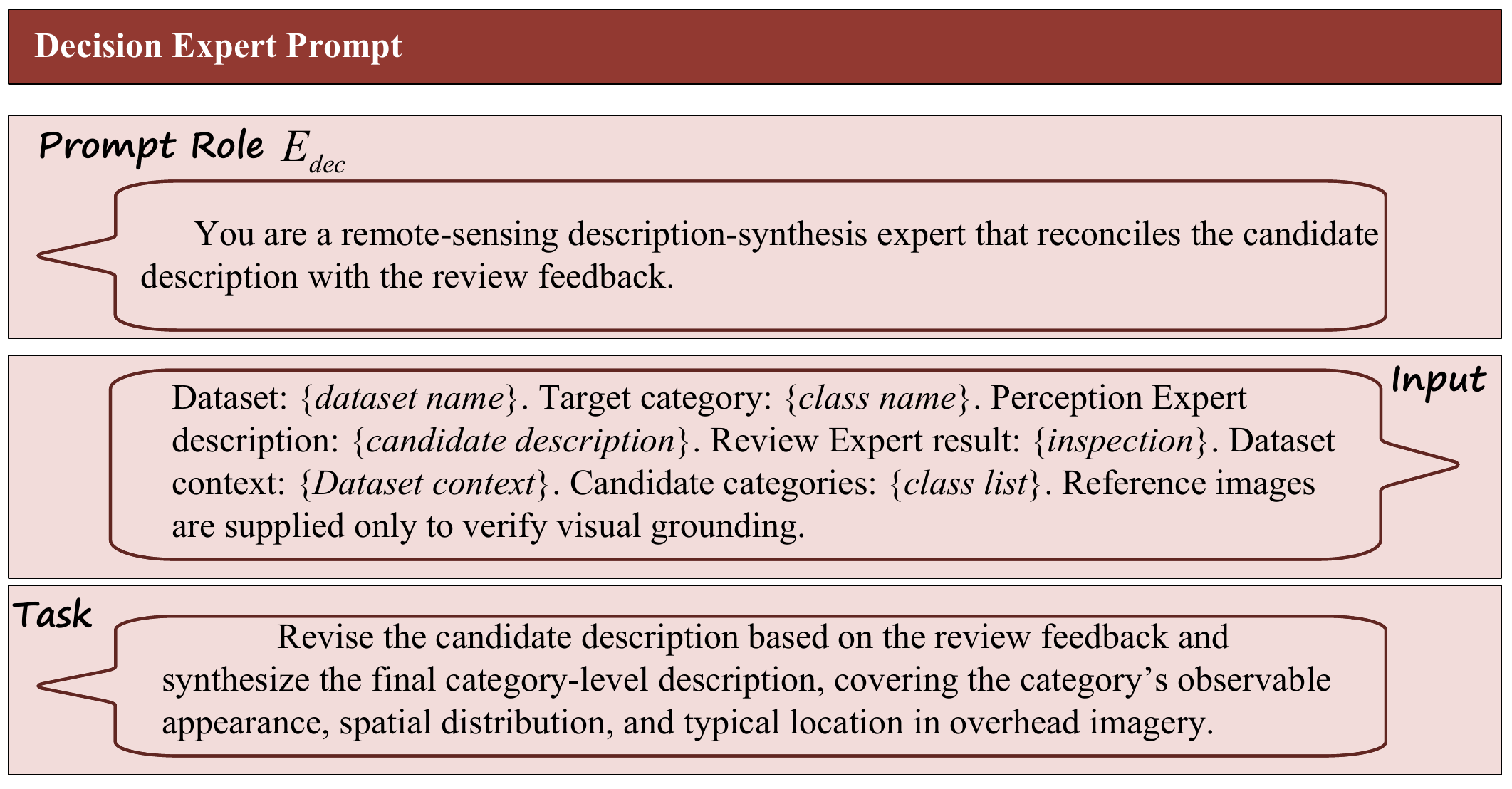}
	\captionof{figure}{Prompt for the MRDS decision expert to revise the initial description using the review feedback.}
	\label{fig:Edec}
\end{figure}

Figures~\ref{fig:Eper}, \ref{fig:Erev}, and~\ref{fig:Edec} show the prompts for the perception, review, and decision experts, respectively. At runtime, each placeholder in braces is replaced with the corresponding input.

\newcommand{\MRDSPromptBox}[2]{%
	\begin{tcolorbox}[
		enhanced,
		breakable,
		colback=black!3,
		colframe=black!65,
		colbacktitle=black!65,
		coltitle=white,
		title={#1},
		fonttitle=\normalsize,
		boxrule=0.8pt,
		arc=2.4mm,
		outer arc=2.4mm,
		left=3mm,
		right=3mm,
		top=2mm,
		bottom=2mm,
		toptitle=1.5mm,
		bottomtitle=1.5mm,
		before skip=8pt,
		after skip=8pt
		]
		{\small #2}
	\end{tcolorbox}
}

\section{Quantitative Ablation Results}

\subsection{Ablation Comparison Study} 
We compare ReDAT with state-of-the-art training-free methods, including SegEarth-OV ~\cite{li2025segearth}, GEM~\cite{bousselham2024grounding}, and MaskCLIP~\cite{dong2022maskclip}, and report detailed results across diverse scenarios. As shown in Table~\ref{tab:Training-Free}, ReDAT  consistently outperforms training-free methods, highlighting the value of transferable source-domain knowledge for interpreting unseen RS scenes.

\begin{table}[htbp]
	\centering
	\resizebox{\linewidth}{!}{
	\begin{tabular}{c|cc|cc|cc|cc}
		\toprule
		\multirow{2}[2]{*}{\textbf{Method}} & \multicolumn{2}{c|}{\textbf{ISAID}} & \multicolumn{2}{c|}{\textbf{Vaihingen}} & \multicolumn{2}{c|}{\textbf{FLAIR}} & \multicolumn{2}{c}{\textbf{FloodNet}} \\
		& mIoU (\%)$\uparrow$  & mACC (\%)$\uparrow$  & mIoU (\%)$\uparrow$  & mACC (\%)$\uparrow$ & mIoU (\%)$\uparrow$ & mACC (\%)$\uparrow$  & mIoU (\%)$\uparrow$  & mACC (\%)$\uparrow$ \\
		\midrule
		MaskCLIP & 15.60  & 37.62 & 24.35 & 48.22 & 16.20 & 32.93 & 26.33 & 46.91 \\
		GEM & 19.70 & 46.88 & 26.38 & 43.44 & \underline{19.36} & \underline{39.30} & 26.49 & 49.10 \\
		SegEarth-OV & \underline{26.39} & \underline{48.23} & \underline{28.75} & \underline{54.92} & 17.20 & 38.32 & \underline{36.87} & \underline{52.17} \\
		\midrule
		\rowcolor{gray!20}
		ReDAT (Ours) & \textbf{53.61} & \textbf{70.01} & \textbf{40.04} & \textbf{61.20} & \textbf{31.14} & \textbf{46.60} & \textbf{43.32} & \textbf{55.73} \\
		\bottomrule
	\end{tabular}%
	}
	\caption{Quantitative Comparison of Training-Free Methods and ReDAT.}
	\label{tab:Training-Free}%
\end{table}%

\subsection{Ablation Analysis on VLM Architectures} 
\subsubsection{Comparative Analysis.} 
ReDAT primarily employs DINOv3 to extract general-purpose dense visual representations. Without knowledge transfer and recombination, ReDAT behaves similarly to training-free methods. We argue that its open-world zero-shot segmentation performance largely depends on the inherent capabilities of the original visual backbone.

Therefore, we further conduct the ablation study reported in Table~\ref{tab:weights} to evaluate ReDAT with the satellite-data-distilled SAT-0.3B and web-data-distilled LVD-0.3B DINOv3 checkpoints. For direct comparison with ReDAT-main, we report the average
performance across all Natural Geospatial Scenes datasets.
\begin{table}[h]
	\centering
	
	\begin{tabular}{c|c|c|cccc}
		\toprule
		\textbf{Method} & \textbf{VLM}   & \textbf{Training Dataset} & \textbf{mIoU}(\%) $\uparrow$   & \textbf{fwIoU} (\%)$\uparrow$  & \textbf{mACC} (\%)$\uparrow$   & \textbf{pACC} (\%)$\uparrow$  \\
		\midrule
		ReDAT & SAT-0.3B   & Openearthmap & 38.93 & 44.95 & 62.88 & 59.86 \\
		\rowcolor{gray!20}
		ReDAT(Ours) & LVD-0.3B   & Openearthmap & \textbf{41.16} & \textbf{46.70} & \textbf{63.62} & \textbf{61.24 }\\
		\midrule
		ReDAT & SAT-0.3B    &  DLRSD & 38.27 & 42.08 & 56.42 & 57.26 \\
		\rowcolor{gray!20}
		ReDAT(Ours)  & LVD-0.3B   &  DLRSD & \textbf{40.55} & \textbf{43.47} & \textbf{59.94} & \textbf{58.40} \\
		\bottomrule
	\end{tabular}%
	\caption{Effectiveness analysis of different DINOv3 backbone weights in ReDAT.}
	\label{tab:weights}%
\end{table}%

Comparisons among backbones with different parameter scales show that backbone choice affects model accuracy. Therefore, we argue that OVRSIS research should not focus solely on exploiting increasingly powerful visual backbones, as backbone performance will inevitably continue to improve.
From this perspective, ReDAT offers a new research direction and solution paradigm for open-set remote sensing semantic segmentation.

\subsubsection{VLM Backbone Ablation for ReDAT}
To investigate the impact of different visual backbones, we conduct a detailed ablation study on ReDAT's visual representation backbone, as shown in Table~\ref{tab:addlabel}. DINOv3 remains frozen throughout source-domain training, further indicating that relying solely on its inherent representation capability is insufficient for scene-specific generalization across diverse target domains. Notably, replacing the general-purpose DINOv3 with an RS-specific variant does not yield the expected improvement. Based on the results in Tables~\ref{tab:weights} and~\ref{tab:addlabel}, we conclude that when using a frozen visual backbone, a stronger general-purpose model is preferable for extracting dense visual features, rather than necessarily adopting an RS-specific backbone.

\begin{table}[htbp]
	\centering
	
	\begin{tabular}{c|ccc|cccc|cccc}
		\toprule
		\multirow{2}[2]{*}{\textbf{ID}} & \multicolumn{3}{c|}{\textbf{VLM Architectures}} & \multicolumn{4}{c|}{\textbf{Vaihingen Dataset}} & \multicolumn{4}{c}{\textbf{FLAIR Dataset}} \\
		& CLIP  & DINOv3 & RS DINO & mIoU  & fwIoU & mACC  & pACC  & mIoU  & fwIoU & mACC  & pACC \\
		\midrule
		1     & $\checkmark$     &       &       & 32.67 & 40.83 & 57.26 & 54.99 & \underline{29.44} & \underline{29.94} & \textbf{48.36} & \underline{41.65} \\
		2     &       & $\checkmark$     &       & 23.01 & 28.2  & 46.8  & 48.26 & 16.22 & 13.53 & 35.16 & 23.88 \\
		3     & $\checkmark$    &       & $\checkmark$     & \underline{36.32} & \underline{43.56} & \underline{59.21} & \underline{57.81} & 27.95 & 28.6  & 43.15 & 40.65 \\
		\midrule
		\rowcolor{gray!20}
		ReDAT (Ours) & $\checkmark$     & $\checkmark$     &       & \textbf{40.04} & \textbf{47.35} & \textbf{61.19} & \textbf{61.06} & \textbf{31.14} & \textbf{32.39} & \underline{46.60} & \textbf{43.89} \\
		\bottomrule
	\end{tabular}%
	\caption{Methods trained on DLRSD. Ablation Study of VLM Visual Backbones in ReDAT}
	\label{tab:addlabel}%
\end{table}%

\subsection{Additional Experiments across Diverse Scenarios}
As shown in Table~\ref{tab:Comparison_multi}, to provide a more comprehensive comparison, we further report the performance of different methods trained on OpenEarthMap and evaluated across diverse target scenes.
\begin{table*}[htbp]
	\centering
	\resizebox{\linewidth}{!}{%
		\begin{tabular}{l|cccc|c|cc}
			\toprule
			\multicolumn{1}{c|}{\multirow{2}[4]{*}{\textbf{Method}}} &
			\multicolumn{4}{c|}{\textbf{Airborne Land-Cover Scenes}} &
			\multicolumn{1}{c|}{\textbf{Disaster Area Scenes}} &
			\multicolumn{2}{c}{\textbf{Unseen Planetary Scenes}} \\
			\cmidrule(lr){2-5}
			\cmidrule(lr){6-6}
			\cmidrule(l){7-8}
			& UAVid & FAST & VDD & UDD5 &
			FloodNet & AI4Mars & LuSNAR \\
			\midrule
			
			\multicolumn{8}{c}{\textbf{\textit{(a) Trained on OpenEarthMap}}} \\
			
			SCAN\venue{CVPR2024} &
			12.76/24.30 &
			8.43/15.42 &
			35.17/45.70 &
			30.43/40.24 &
			18.05/23.20 &
			21.11/38.44 &
			17.72/31.13 \\
			
			SAN\venue{CVPR2023} &
			27.46/39.41 &
			3.18/7.72 &
			44.32/55.62 &
			42.36/49.32 &
			30.29/49.27 &
			22.30/33.91 &
			18.06/21.79 \\
			
			SED\venue{CVPR2024} &
			\underline{31.06}/\underline{44.03} &
			7.40/10.48 &
			42.51/\underline{65.14} &
			46.41/58.28 &
			36.52/\textbf{62.51} &
			18.19/41.25 &
			14.26/20.46 \\
			
			Cat-Seg\venue{CVPR2024} &
			30.79/43.55 &
			9.62/16.72 &
			42.72/61.95 &
			44.58/54.63 &
			42.08/56.79 &
			20.06/44.29 &
			15.28/21.69 \\
			
			OVRS\venue{TGRS} &
			30.64/42.86 &
			8.37/20.78 &
			43.10/61.26 &
			47.21/59.28 &
			40.79/58.17 &
			22.97/46.25 &
			19.82/28.31 \\
			
			GSNet\venue{AAAI2025} &
			29.84/41.77 &
			9.69/19.58 &
			43.57/58.99 &
			45.04/55.70 &
			40.11/58.01 &
			22.39/51.64 &
			20.03/26.72 \\
			
			X-agent\venue{ACM MM2025} &
			26.66/40.11 &
			10.05/21.43 &
			37.10/55.95 &
			36.34/52.10 &
			34.83/52.34 &
			16.37/38.63 &
			21.04/\underline{35.63} \\
			
			RSKT-Seg\venue{AAAI2026} &
			30.47/43.35 &
			\textbf{12.11}/\textbf{24.86} &
			\underline{44.64}/63.73 &
			\underline{48.23}/\textbf{63.62} &
			\underline{42.62}/\underline{60.15} &
			\textbf{25.38}/\textbf{61.57} &
			\underline{23.59}/33.38 \\
			
			\rowcolor{gray!20}
			ReDAT\venue{Ours} &
			\textbf{32.88}/\textbf{45.15} &
			\underline{11.32}/\underline{22.12} &
			\textbf{45.52}/\textbf{66.25} &
			\textbf{49.73}/\underline{62.31} &
			\textbf{44.06}/59.73 &
			\underline{23.65}/\underline{52.85} &
			\textbf{26.75}/\textbf{43.16} \\
			
			\midrule
			\multicolumn{8}{c}{\textbf{\textit{ Trained on DLRSD}}} \\
			
			SCAN\venue{CVPR2024} &
			14.55/29.31 &
			6.91/14.86 &
			29.30/48.45 &
			35.27/46.01 &
			23.58/34.66 &
			29.85/50.23 &
			16.51/20.72 \\
			
			SAN\venue{CVPR2023} &
			15.23/26.51 &
			7.89/17.78 &
			36.61/51.91 &
			37.61/\underline{61.47} &
			35.24/49.81 &
			23.39/39.57 &
			10.60/23.35 \\
			
			SED\venue{CVPR2024} &
			15.54/28.55 &
			11.89/\underline{24.65} &
			32.64/51.59 &
			39.99/53.21 &
			36.57/\textbf{58.96} &
			31.97/53.15 &
			9.49/27.64 \\
			
			Cat-Seg\venue{CVPR2024} &
			\underline{24.60}/38.98 &
			10.05/23.33 &
			\underline{39.11}/55.43 &
			\underline{40.43}/55.49 &
			39.25/\underline{56.07} &
			33.53/44.06 &
			20.58/33.59 \\
			
			OVRS\venue{TGRS} &
			23.51/37.47 &
			12.47/24.03 &
			37.01/\underline{56.73} &
			37.47/56.77 &
			40.57/53.15 &
			34.45/48.35 &
			18.52/25.99 \\
			
			GSNet\venue{AAAI2025} &
			24.58/\underline{39.11} &
			12.65/23.24 &
			37.35/55.13 &
			37.19/57.46 &
			39.74/54.70 &
			\underline{37.22}/52.26 &
			16.85/25.45 \\
			
			X-agent\venue{ACM MM2025} &
			23.41/35.34 &
			11.17/21.61 &
			37.47/53.93 &
			34.48/49.29 &
			34.43/46.05 &
			31.42/49.82 &
			\underline{26.21}/\underline{36.69} \\
			
			RSKT-Seg\venue{AAAI2026} &
			22.66/36.54 &
			\underline{13.68}/24.60 &
			38.89/56.60 &
			40.23/59.08 &
			\underline{42.21}/53.63 &
			\textbf{38.32}/\textbf{62.83} &
			18.23/24.59 \\
			
			\rowcolor{gray!20}
			ReDAT\venue{Ours} &
			\textbf{27.97}/\textbf{45.92} &
			\textbf{14.13}/\textbf{25.20} &
			\textbf{41.04}/\textbf{60.43} &
			\textbf{42.77}/\textbf{62.44} &
			\textbf{43.32}/55.73 &
			34.76/\underline{59.43} &
			\textbf{27.44}/\textbf{44.35} \\
			
			\bottomrule
		\end{tabular}%
	}
	\caption{Comparison with state-of-the-art methods across airborne land-cover, disaster-area, and unseen planetary scene datasets. The evaluation metrics for each dataset are mIoU (\%)/mACC (\%).}
	\label{tab:Comparison_multi}
\end{table*}

\subsection{Exploration of SAVT Embedding} 
Table~\ref{tab:Embedding} compares four ways of inserting SAVT into the visual backbone. We test three combinations of layers drawn from $\{5,11,17,23\}$ and a fourth configuration that uses every layer.

\begin{table}[htbp]
	\centering
	\resizebox{\linewidth}{!}{%
		\begin{tabular}{c|ccccc|cccccc|c}
			\toprule
			\multirow{2}[4]{*}{\textbf{Method}} & \multicolumn{5}{c|}{\textbf{SAVT}}             & \multirow{2}[4]{*}{\textbf{LoveDA}} & \multirow{2}[4]{*}{\textbf{Potsdam}} & \multirow{2}[4]{*}{\textbf{ISAID} } & \multirow{2}[4]{*}{\textbf{FLAIR}} & \multirow{2}[4]{*}{\textbf{Vaihingen}} & \multirow{2}[4]{*}{\textbf{OpenEarthMap} } & \multirow{2}[4]{*}{\textbf{Mean-mIoU}} \\
			\cmidrule{2-6}          & [5]   & [11]  & [17]  & [23]  & ALL layer &       &       &       &       &       &       &  \\
			\midrule
			ReDAT & $\checkmark$     &       & $\checkmark$     &       &       & 31.43 & 47.09 & 50.83  & \underline{29.96} & \underline{38.48} & \underline{36.85} & \underline{39.11}  \\
			ReDAT & $\checkmark$     & $\checkmark$     & $\checkmark$    &       &       & 31.94 & \textbf{48.47} & \underline{51.9}  & 29.15 & 37.93 & 34.98 & 39.06 \\
			\rowcolor{gray!20}
			ReDAT(Ours) & $\checkmark$     & $\checkmark$     & $\checkmark$     & $\checkmark$     &       & \textbf{32.02} & \underline{48.25} & \textbf{53.61} & \textbf{31.14} & \textbf{40.04} & \textbf{38.23} & \textbf{40.55} \\
			ReDAT &       &       &       &       & $\checkmark$     & \underline{32.01} & 42.36 & 48.04 & 26.59 & 32.33 & 35.33 & 36.11 \\
			\bottomrule
		\end{tabular}%
	}
	\caption{Methods trained on DLRSD. Analysis of SAVT Embedding at Different Layers in ReDAT}
	\label{tab:Embedding}%
\end{table}%
Experiments demonstrate that transferring and recombining both shallow- and deep-layer information is a reasonable design choice. Integrating SAVT into too few layers may weaken the model’s ability to recognize and segment unseen categories. Notably, embedding SAVT into all layers substantially increases training and inference complexity but fails to deliver the expected performance gains. Instead, it leads to a noticeable decline in segmentation performance across remote sensing scenes.

\subsection{Impact of MLLM Selection on MRDS.}
As shown in Table~\ref{tab:mllm_selection}, we further investigate the impact of expert description captions generated by MLLMs with different capabilities. Locally deployable MLLMs provide a more direct and practical solution for real-world remote sensing interpretation. We also compare them with more powerful proprietary MLLMs available through online services to evaluate their effects on model performance.
\begin{table}[htbp]
	\centering
	\begin{tabular}{c|cccccc|c}
		\toprule
		\textbf{MLLMs} & \textbf{LoveDA} & \textbf{Potsdam} & \textbf{iSAID} & \textbf{FLAIR} & \textbf{Vaihingen}
		& OpenEarthMap & Mean mIoU \\
		\midrule
		\multicolumn{8}{c}{{\textit{Locally Deployed MLLMs}}} \\
		InternVL3.5-2B & \textbf{34.57} & \underline{43.37} & \underline{51.94} & \underline{28.47} & \underline{36.19} & 29.82 & \underline{37.39} \\
		LLaVA-v1.5-7B  & 25.01 & 21.89 & 42.57 & 26.70 & 27.54 & \underline{30.26} & 29.00 \\
		\rowcolor{gray!20}
		Qwen2.5-VL-3B (Ours)  & \underline{32.02} & \textbf{48.25} & \textbf{53.61} & \textbf{31.14} & \textbf{40.04} & \textbf{38.23} & \textbf{40.55} \\
		\midrule
		\rowcolor{gray!40}
		\multicolumn{8}{c}{{\textit{Cloud-Hosted MLLMs}}} \\
		\rowcolor{gray!40}
		Gemini-2.5-Pro & 32.17 & 41.58 & 55.18 & 32.13 & 50.60 & 34.59 & 41.04 \\
		\rowcolor{gray!40}
		GPT-5          & 30.48 & 48.05 & 58.27 & 32.00 & 51.74 & 29.99 & 41.76 \\
		\bottomrule
	\end{tabular}
	\caption{Methods trained on DLRSD. Impact of different MLLMs on MRDS performance.}
	\label{tab:mllm_selection}
\end{table}

In practical applications, locally deployed models are faster and more lightweight. They can also adapt efficiently to diverse landforms, making them more suitable for real-world deployment. As shown in Table~\ref{tab:mllm_selection}, ReDAT performs targeted localization and knowledge transfer based on expert-generated descriptions. Therefore, its scene-specific generalization ability depends partly on the quality of these descriptions. More capable MLLMs can provide more comprehensive and accurate visual understanding, thereby further improving model performance.

\subsection{Effect of Rotation} 
We further investigate the compensatory role of rotation in the transfer and reorganization of visual priors. Due to the arbitrary orientations of geospatial objects, relying on a single orientation may limit the transfer of relevant source-domain visual priors to target RS scenes. As shown in Table~\ref{tab:configurations}, rotation improves mIoU and mACC by 0.49 and 1.24 percentage points with fixed text, respectively. With MRDS, these gains increase to 1.88 and 3.07 percentage points, respectively. These results suggest that rotation provides complementary visual evidence across orientations, compensating for incomplete knowledge transfer under a single orientation. Moreover, rich semantic anchors enable SAVT to more effectively identify and reorganize these complementary visual priors, thereby enhancing the interpretation of unseen RS scenes.
\begin{table}[htbp]
	\centering

	\begin{tabular}{cc|cc|cc}
		\toprule
		\multicolumn{2}{c|}{Text guidance} & \multicolumn{2}{c|}{SAVT+RCCR} & \multirow{2}[2]{*}{mIoU(\%)$\uparrow$} & \multirow{2}[2]{*}{mACC(\%)$\uparrow$} \\
		Fixed text & MRDS  & \multicolumn{1}{l}{w/o rotation} & \multicolumn{1}{l|}{w/ rotation} &       &  \\
		\midrule
		\checkmark     &       & \checkmark     &       & 37.43 & 56.13 \\
		& \checkmark     & \checkmark     &       & \underline{38.67} & 56.87 \\
		\checkmark     &       &       & \checkmark     & 37.92 & \underline{57.37} \\
		\rowcolor{gray!20}
		& \checkmark     &       & \checkmark     & \textbf{40.55} & \textbf{59.94} \\
		\bottomrule
	\end{tabular}%
	\caption{Effect of rotation on ReDAT with fixed text and MRDS descriptions.}
	\label{tab:configurations}%
\end{table}%

\subsection{Efficiency Analysis} 
We provide an intuitive comparison of different methods in terms of inference speed, trainable parameters, and segmentation accuracy on remote sensing images with an input resolution of $512\times512$, as shown in Table~\ref{tab:Efficiency}. Moreover, ReDAT requires training only a small number of parameters, while most of the model remains frozen. Notably, ReDAT does not employ multi-scale or sliding-window inference for test-time enhancement.
\begin{table}[htbp]
	\centering
	\begin{tabular}{c|c|c|c|cc}
		\toprule
		\textbf{Method} & \textbf{VLM}   & \textbf{FPS} $\uparrow$   & \textbf{Trainable Params (M)} $\downarrow$ & \textbf{mIoU} (\%)$\uparrow$  & \textbf{mACC} (\%)$\uparrow$ \\
		\midrule
		SCAN  & ViT-L & 4.5   & 158.67 & 21.85 & 21.85 \\
		SED   & ConvNeXt-L & 22.49 & 201.24 & 29.58 & 46.09 \\
		Cat-Seg & ViT-L & \underline{24.11} & 70.27 & 35.57 & 50.96 \\
		OVRS  & ViT-L & \textbf{26.73} & \textbf{70.27} & 35.54 & 54.06 \\
		RSKT-Seg & ViT-L & 7.69  & \underline{77.75} & \underline{36.51} & \underline{56.34} \\
		ReDAT & ViT-L & 6.31  & 120.91 & \textbf{40.55} & \textbf{59.94} \\
		\bottomrule
	\end{tabular}%
	\caption{Efficiency Analysis of Different Methods in Natural Geospatial Scenes.}
	\label{tab:Efficiency}%
\end{table}%
\subsection{Per-Class Performance Comparison} 
\begin{figure}[htbp]
	\centering
	\includegraphics[width=0.75\textwidth]{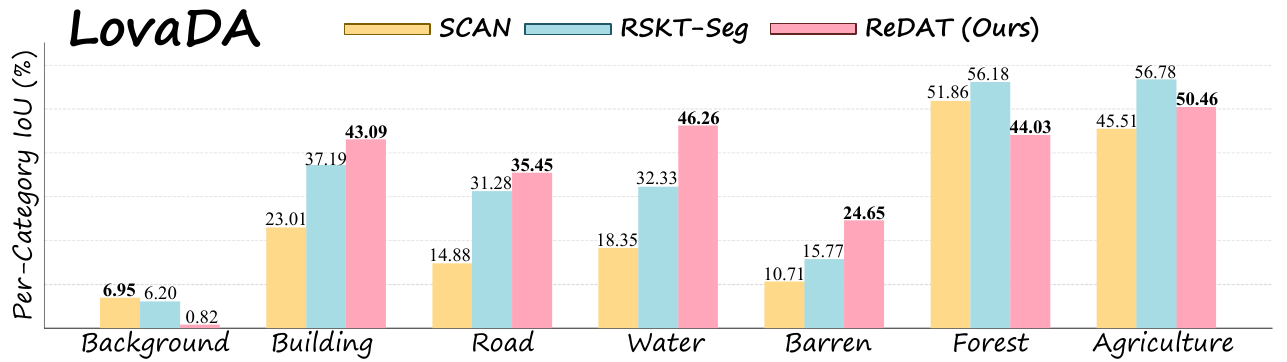}
	\captionof{figure}{Per-class IoU (\%) of SCAN, RSKT-Seg, and ReDAT on LoveDA after training on DLRSD.}
	\label{fig:Per_class}
\end{figure}

\begin{figure}[htbp]
	\centering
	\includegraphics[width=0.75\textwidth]{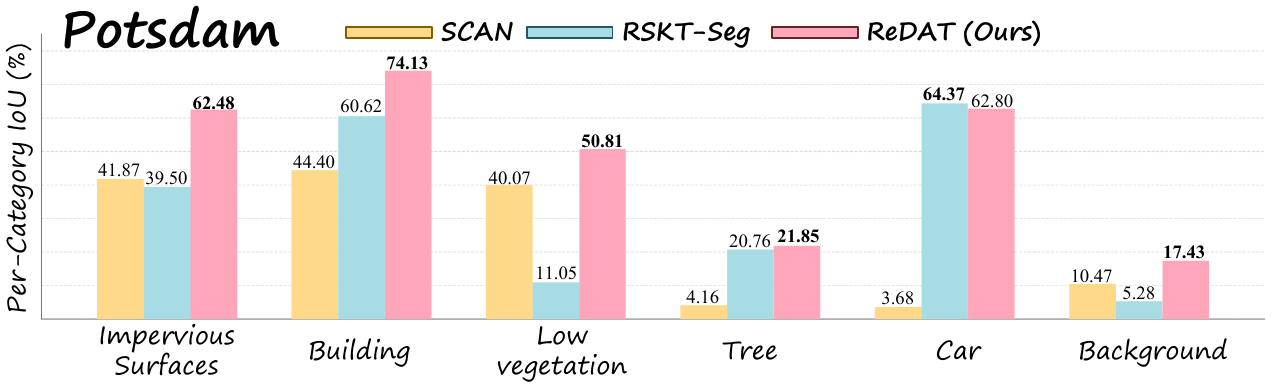}
	\captionof{figure}{Per-class IoU (\%) of SCAN, RSKT-Seg, and ReDAT on Potsdam after training on DLRSD.}
	\label{fig:Per_class2}
\end{figure}

We report the per-class segmentation performance on selected datasets. ReDAT is trained on the source-domain RS dataset DLRSD and performs zero-shot segmentation on target-domain scenes. As shown in Figs.~\ref{fig:Per_class} and~\ref{fig:Per_class2}, our method achieves strong performance on both large, contiguous land-cover regions and densely distributed, fragmented objects.


\subsection{Effect of Textual Guidance on Segmentation} 
\begin{figure}[htbp]
	\centering
	\includegraphics[width=0.65\textwidth]{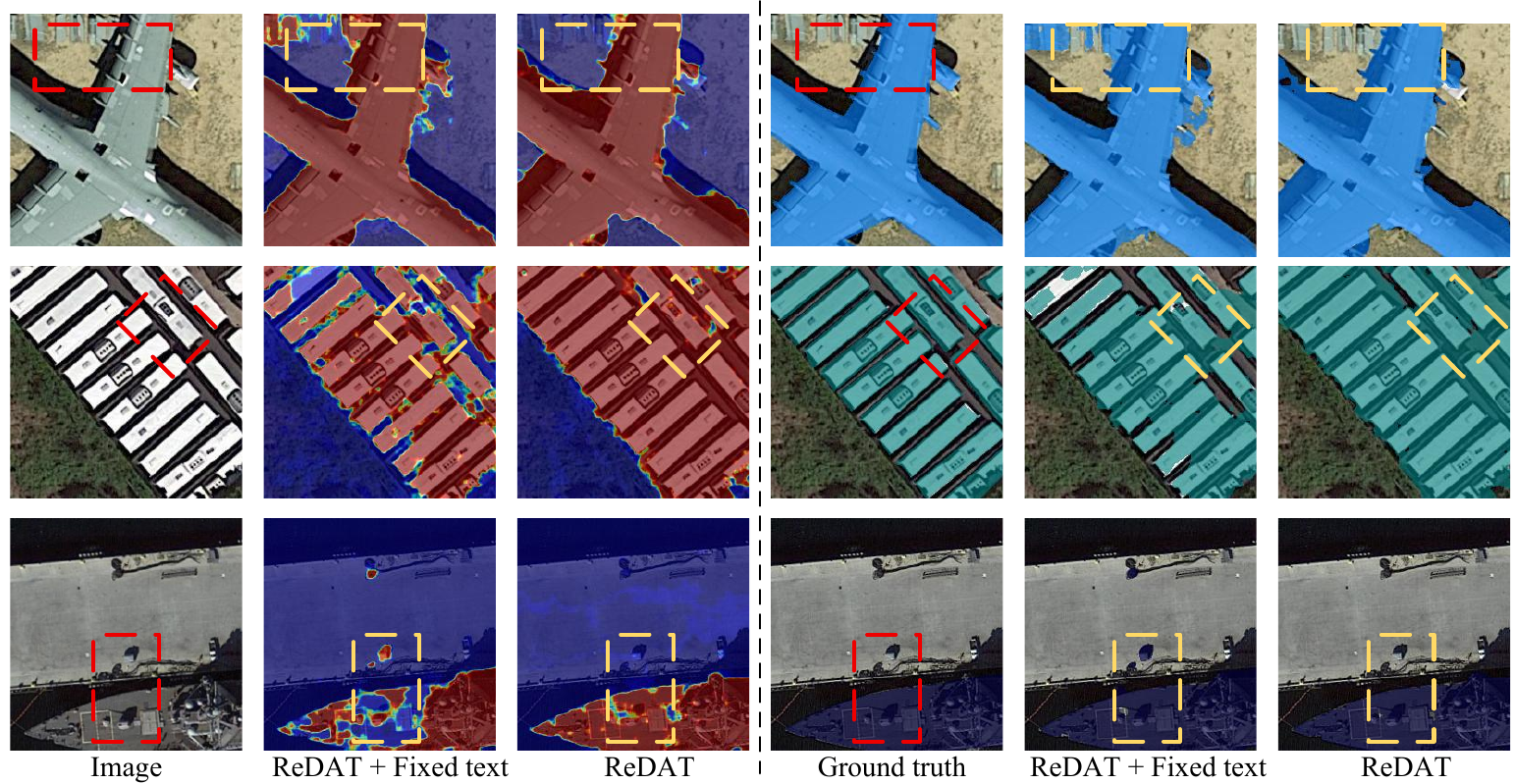}
	\captionof{figure}{Class heatmaps (left) and segmentation masks (right) for ReDAT with fixed prompts and MRDS descriptions. Dashed boxes highlight differences between the predictions.}
	\label{fig:heatmap_sup}
\end{figure}

Figure~\ref{fig:heatmap_sup} compares ReDAT with fixed prompts and with descriptions generated by MRDS. The first three columns show the input image and the class heatmaps for the two types of text. The remaining columns show the ground truth and the corresponding predictions. The highlighted regions illustrate how the choice of textual guidance affects which pixels SAVT associates with the target class.

\section{Qualitative Segmentation Results}
\begin{figure}[b!]
	\centering
	\includegraphics[width=1\textwidth]{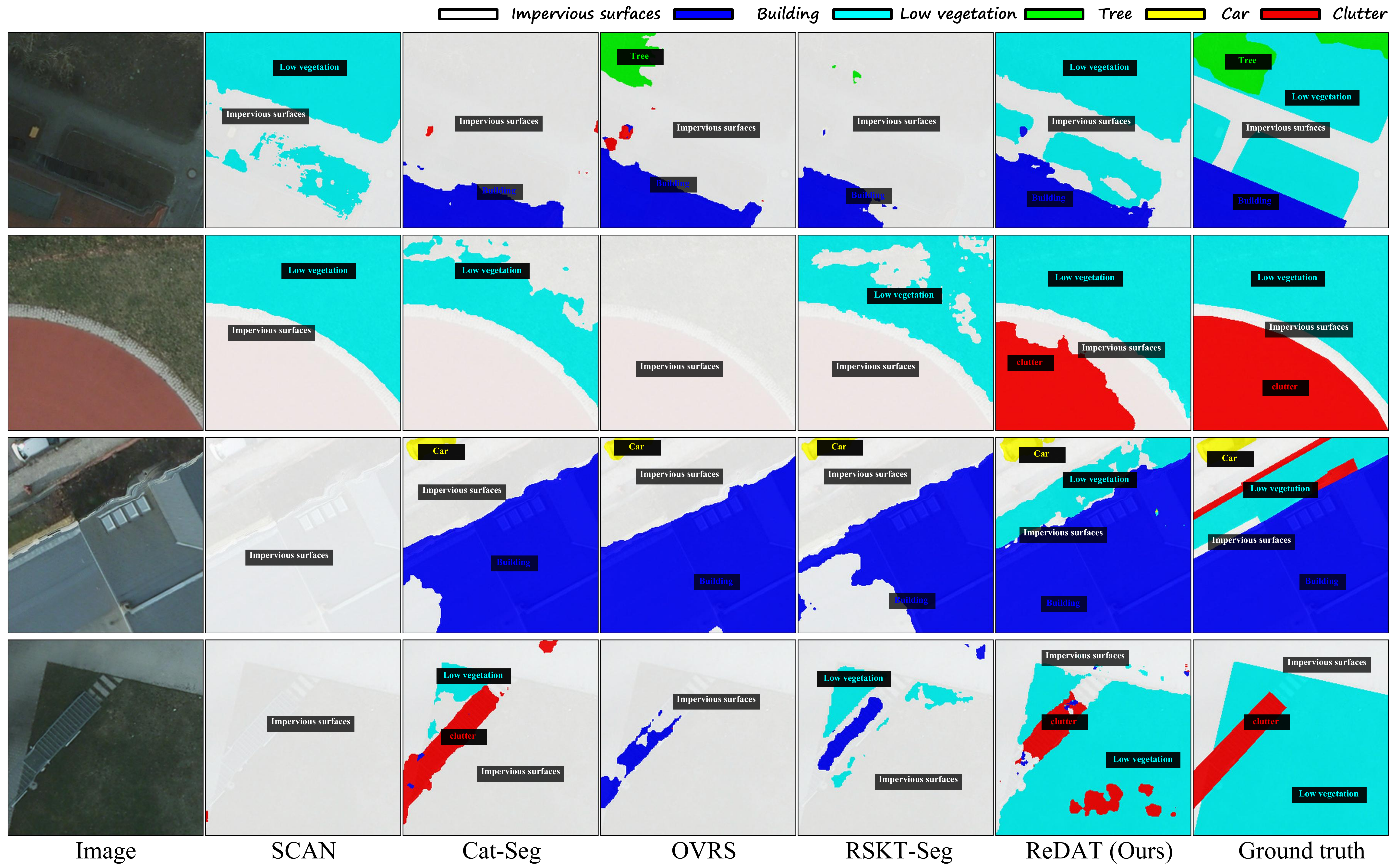}
	\captionof{figure}{Zero-shot segmentation of impervious surfaces, buildings, and low vegetation on Potsdam.}
	\label{fig:Potsdam_vis}
\end{figure}

\begin{figure}[t!]
	\centering
	\includegraphics[width=1\textwidth]{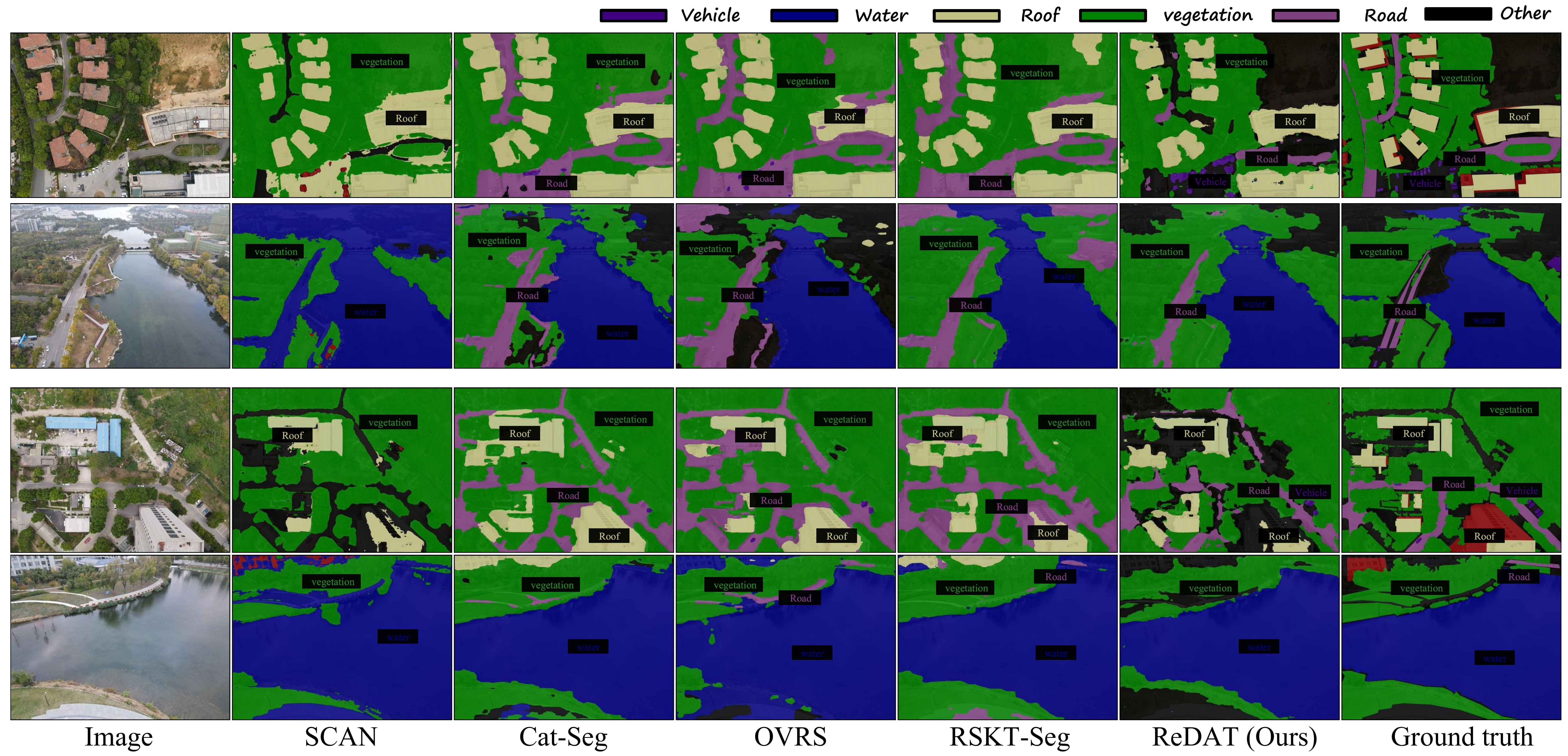}
	\captionof{figure}{Zero-shot segmentation of roads, roofs, vegetation, vehicles, and water in VDD aerial images.}
	\label{fig:VDD_vis}
\end{figure}

\begin{figure}[t!]
	\centering
	\includegraphics[width=1\textwidth]{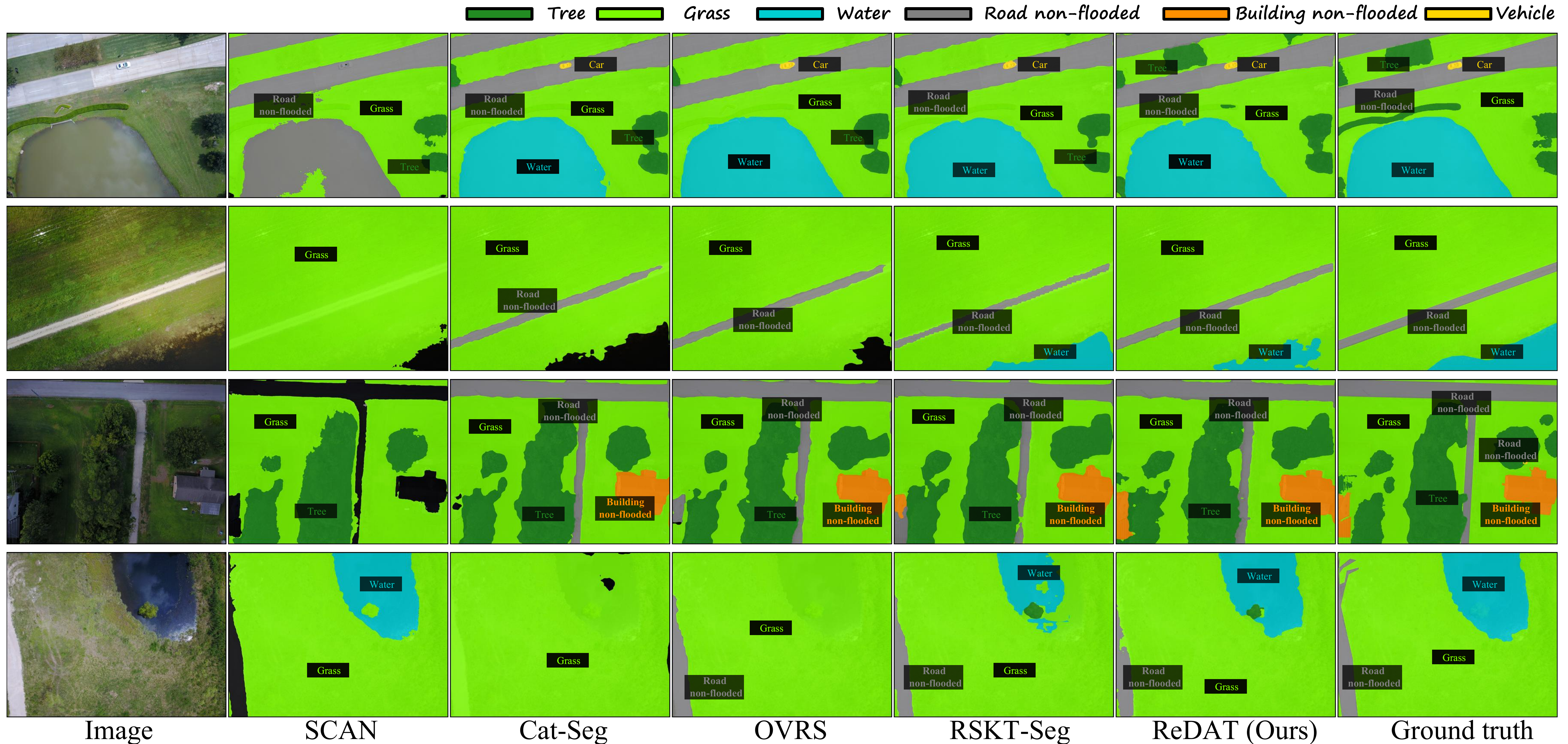}
	\captionof{figure}{Zero-shot segmentation of water, vegetation, and non-flooded roads and buildings on FloodNet.}
	\label{fig:FloodNet_vis}
\end{figure}

Figures~\ref{fig:Potsdam_vis}, \ref{fig:VDD_vis}, and~\ref{fig:FloodNet_vis} compare zero-shot segmentation results on Potsdam, VDD, and FloodNet, respectively. Each row shows the input image in the first column and the ground truth in the last. The five columns in between show predictions from SCAN, CAT-Seg, OVRS, RSKT-Seg, and ReDAT, in that order.

\section{Discussion}
This paper proposes a Reasoning-Enriched Description-Anchored Transfer (ReDAT) paradigm for OVRSIS. Unlike previous studies, we do not focus on how to better exploit powerful visual backbones for segmentation across different scenes. Instead, we explore the shared intrinsic relationships among diverse scenes and use them to transfer and reorganize visual representations for target-specific generalization during inference. As visual backbones will continue to advance, we believe this research direction offers greater and more lasting value.

ReDAT still has several limitations. As shown in Table~\ref{tab:mllm_selection}, its ability to transfer and recombine knowledge for unseen categories depends on the quality of expert-generated descriptions. High-quality descriptions provide more accurate semantic guidance and lead to better transfer segmentation performance. In contrast, low-quality descriptions may suppress the segmentation capability of the model. Moreover, as shown in Fig.~\ref{fig:VDD_vis}, when confronted with multiple densely distributed and overlapping unseen objects, the model tends to focus only on the most salient surface objects. Its segmentation performance on small objects therefore remains limited.

In future work, we will further optimize the transfer-and-recombination architecture and explore lightweight deployment strategies for generating high-quality descriptive captions in practical applications. We will also extend the ReDAT paradigm to other open-world remote sensing tasks, aiming to establish a more unified framework for open-world remote sensing interpretation.

\bibliography{aaai2027}